\documentclass[9pt,shortpaper,twoside,web]{ieeecolor}
\usepackage{generic}
\usepackage{cite}
\usepackage{colortbl}    
\usepackage{amsmath,amssymb,amsfonts}
\usepackage[justification=centering]{caption}
\usepackage{algorithmic}
\usepackage{graphicx}
\usepackage{textcomp}
\usepackage{multirow}
\usepackage{subfigure}
\usepackage{makecell}
\usepackage{pifont}
\def\BibTeX{{\rm B\kern-.05em{\sc i\kern-.025em b}\kern-.08em
    T\kern-.1667em\lower.7ex\hbox{E}\kern-.125emX}}
\begin{document}
\title{Pathology-Oriented Unified Parameter-Efficient Fine-Tuning for Cataract Classification}
\author{Zunjie~Xiao, Tianhang~Liu, Yinglin Zhang, Risa~Higashita, Jiang~Liu ~\IEEEmembership{Senior~Member,~IEEE}
\thanks{\copyright~2026 IEEE. Personal use of this material is permitted. All other uses require prior authorization from IEEE, regardless of the present or future medium. This includes reproduction or republication for advertising and promotional purposes, incorporation into collective works, resale, redistribution through servers or mailing lists, and reuse of copyrighted portions of this article in other works.}
\thanks{This work was supported in part by the National Natural Science Foundation of China (No. 82672642) and the Shenzhen Medical Research Funds, China (No. D2602016). (Corresponding authors: Risa~Higashita and Jiang~Liu, e-mails: lisahigashita@gmail.com, liuj@sustech.edu.cn.)}
\thanks{Zunjie~Xiao and Jiang~Liu are with Ningbo Eye Hospital, Ningbo 315040, China.}
\thanks{Zunjie~Xiao, Tianhang~Liu, Yinglin~Zhang, Risa~Higashita, and Jiang~Liu are with the Research Institute of Trustworthy Autonomous Systems and the Department of Computer Science and Engineering, Southern University of Science and Technology, Shenzhen 518055, China.}
\thanks{Risa~Higashita is also with Tomey Corporation, Nagoya 451-0051, Japan.}
\thanks{Jiang~Liu is also with the School of Computer Science, University of Nottingham Ningbo China, Ningbo 315100, China.}
\thanks{Jiang~Liu and Risa~Higashita are also with Changchun University, Changchun 130022, China.}
}
% \thanks{The next few paragraphs should contain 
% the authors' current affiliations, including current address and e-mail. For 
% example, F. A. Author is with the National Institute of Standards and 
% Technology, Boulder, CO 80305 USA (e-mail: author@boulder.nist.gov). }
% \thanks{S. B. Author, Jr., was with Rice University, Houston, TX 77005 USA. He is 
% now with the Department of Physics, Colorado State University, Fort Collins, 
% CO 80523 USA (e-mail: author@lamar.colostate.edu).}
% \thanks{T. C. Author is with 
% the Electrical Engineering Department, University of Colorado, Boulder, CO 
% 80309 USA, on leave from the National Research Institute for Metals, 
% Tsukuba, Japan (e-mail: author@nrim.go.jp).}}

\maketitle

\begin{abstract}
Cataract is the leading cause of blindness and vision impairment globally. Although deep neural networks (DNNs) have advanced automated cataract classification, developing accurate and reliable models remains challenging due to the scarcity of high-quality annotated medical images and the expensive computational cost. Recently, prompt learning and adapter learning have emerged as promising parameter-efficient fine-tuning (PEFT) methods to transfer pre-trained vision foundation models (VFMs) to medical image analysis. However, these methods still face two main challenges in tackling cataract classification: 1) prompt learning typically incurs increased computational cost as the number of visual prompts grows; 2) adapter learning fails to fully exploit cataract-specific pathological characteristics, which might lead to biased predictions. To address these issues, we propose a novel \textbf{Pathology-Oriented Unified Parameter-Efficient Fine-Tuning (POU-PEFT)} framework for automated cataract classification under anterior segment optical coherence tomography (AS-OCT) images by jointly leveraging pathology-aware prompts and cataract-specific pathological characteristics. Specifically, POU-PEFT employs an Efficient Pathology-aware Prompt Injection Block to construct effective cross-interactions between pathology-aware prompts and visual tokens in an external manner instead of the internal manner. Additionally, we introduce a plug-and-play adapter, dubbed \textbf{Pathology Representation Enhancement}, to adaptively adjust the relative significance of tokens by mining the merits of cataract-specific pathology characteristics. Extensive experiments on three AS-OCT-based cataract datasets demonstrate that POU-PEFT consistently outperforms state-of-the-art PEFT methods in terms of cataract classification performance and fairness, as well as enabling more efficient cross-interactions between pathology-aware prompts and visual tokens than conventional internal prompt learning.
% Further analysis suggests that efficient specific-task knowledge mining from VFMs is helpful in constructing advanced and fair cataract classification models.
\end{abstract}


% PRE adapter
\section{Introduction}
\label{sec:intro}
Cataract accounts for approximately 50\% of blindness and 33\% of visual impairment cases in the world~\cite{steinmetz2021causes}. With global aging, the prevalence of cataract has continued to rise, attracting growing attention from both clinicians and scientific researchers. According to the locations of lens opacity, cataracts can be roughly categorized into three subtypes: nuclear cataract (NC), cortical cataract (CC), and posterior subcapsular cataract (PSC)~\cite{zhang2022machine,han2025automated}. Artificial intelligence (AI) aided diagnosis techniques have been considered a promising means for accurate cataract classification, helping clinicians develop customized intervention and treatment strategies for patients with cataracts.

\begin{figure}[t]
\centering
\centerline{\includegraphics[width=0.9\linewidth]{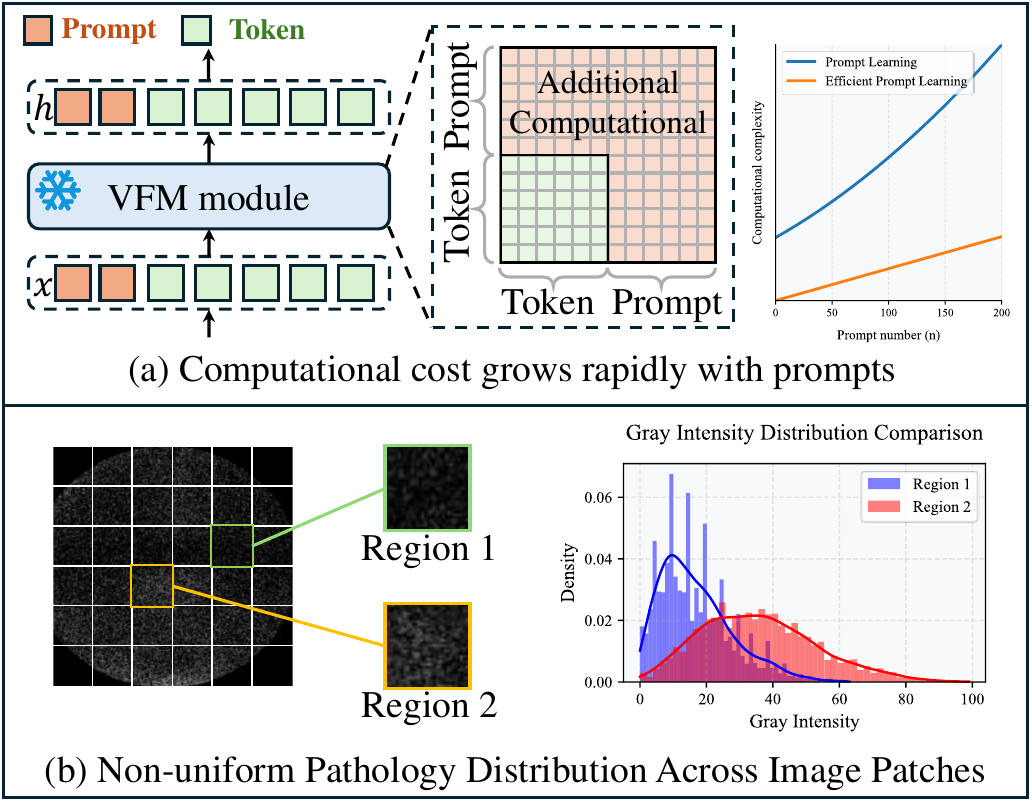}}
\caption{Illustration of two main challenges in employing mainstream PEFT techniques for automated cataract classification based on pre-trained vision foundation models. \textbf{(a)} The computational cost of prompt learning methods scales approximately as $O(K^2)$, where $K$ denotes the number of visual prompts. In contrast, the orange curve shows that the proposed EPPI significantly reduces computational overhead. \textbf{(b)} Non-uniform opacity pathology distributions of NC in AS-OCT images. Here, we present the pixel intensity distributions of two selected regions to illustrate pathological differences. Region 2 exhibits higher intensity values, suggesting more severe opacity and greater importance for the final decision.}
\label{fig1}
\end{figure}

In recent years, deep neural networks (DNNs) have greatly advanced automated cataract classification across different ophthalmic imaging modalities, e.g., slit-lamp images and AS-OCT images~\cite{keenan2022deeplensnet,chen2025addressing,mackenbrock2025quantitative,son2022deep,zhang2024regional}. Junayed et al. \cite{junayed2021cataractnet} proposed CataractNet for automatic cataract detection from fundus images. Tham et al. \cite{tham2022detecting} applied convolutional neural networks (CNNs) to detect visually significant cataracts on fundus images. Wang et al. \cite{wang2023transformer} proposed TKD-Net to detect cortical cataract. Gu et al. \cite{gu2024ranking} proposed Ranking-MFCNet to classify cataract severity levels from AS-OCT images by integrating a ranking-based framework with multi-scale feature calibration. Song et al. \cite{song2024discriminative} developed a fine-grained classification model for automated NC classification. Zhang et al.~\cite{zhang2024regional} developed a regional context-based recalibration network (RCRNet) to recognize severity levels of NC. Xiao et al. \cite{xiao2024multi} proposed the multi-style spatial attention network (MSSANet) to classify severity levels of CC in AS-OCT. Despite these advances, constructing an accurate and robust DNN-based cataract classification model under AS-OCT images still faces two challenges: 1) Massive and high-quality labeled AS-OCT images are difficult to collect. 2) Expensive computational resources are not easy to obtain.

% Despite these advances, developing an accurate and robust DNN-based cataract classification model remains challenging due to two major factors: \textcolor{blue}{(1) task-specific AS-OCT datasets are typically limited in scale, making it difficult to reliably train or fully fine-tune complex models; and (2) adapting such models incurs substantial computational and memory overhead.}

Recently, parameter-efficient fine-tuning (PEFT) techniques (such as prompt learning and adapter learning) have successfully transferred pre-trained vision foundation models (VFMs) to medical image analysis \cite{radford2021learning,zhang2024efficient,ZHAO2025112194}, providing an efficient alternative for addressing the aforementioned challenges in developing accurate cataract classification models. 
Prompt learning methods typically embed visual prompts into shallow transformer layers as additional learnable information, aiming to guide VFMs to produce task-specific outputs. Jia et al.~\cite{jia2022visual} infused visual prompts into image encoders of VFMs and achieved good performance. Herzig et al.~\cite{herzig2024promptonomyvit} proposed a multi-task prompt learning framework, termed PromptonomyViT, for video understanding. Zhang et al.~\cite{zhang2024semantic} proposed the semantic-oriented visual prompt learning method for automated diabetic retinopathy grading. 
However, these prompt learning methods often increase the computational overhead of VFMs as the number of visual prompts grows, as shown in Fig.~\ref{fig1}(a), thereby limiting their applicability to downstream tasks, especially in medical image analysis.
In contrast, adapter learning methods incorporate lightweight modules into specific layers of VFMs, enabling efficient representation adaptation to downstream learning tasks without modifying the pre-trained parameters of VFMs~\cite{yang2023aim}.  Houlsby et al.~\cite{houlsby2019parameter} first introduced adapter layers as bottleneck modules to adjust feature representations with only a minimal increase in the number of parameters. Jie et al.~\cite{jie2024convolutional} introduced a convolution-based adapter termed Convpass by utilizing hard-coded inductive biases of convolutional layers to better align with visual tasks. Nevertheless, these adapter learning methods still have limitations in capturing informative pathological token representations because they do not explicitly exploit disease-specific pathological characteristics.

Additionally, it is well acknowledged that opacity distributions in NC are non-uniform on AS-OCT images. As shown in Fig.~\ref{fig1}(b), Region 2 exhibits higher intensity values than Region 1, indicating more severe opacity and greater importance for accurate cataract diagnosis. Similar non-uniform opacity distributions can also be observed in CC and PSC on AS-OCT images. Previous studies have shown that regional intensity and its statistical variations provide quantitative assessments of cataract opacity in AS-OCT images~\cite{zhang2023nuclear}. This raises a natural question: Can such regional opacity variations be incorporated into the model design to enhance pathology-related representation learning?

% \textcolor{blue}{Previous AS-OCT studies have shown that regional intensity and its statistical variation provide quantitative indications of cataract opacity~\cite{zhang2024regional}; accordingly, we treat the non-uniform opacity distribution as a pathology prior and use Avg and Std as complementary descriptors of token-response magnitude and dispersion.}

Motivated by the above systematic analysis, we propose a novel Pathology-Oriented Unified Parameter-Efficient Fine-Tuning (POU-PEFT) framework for automated cataract classification based on AS-OCT images, which aims to jointly leverage pathology-aware prompts and cataract-specific pathological characteristics for knowledge transfer from pre-trained VFMs to cataract feature representations. Specifically, POU-PEFT employs a well-designed \textbf{Efficient Pathology-aware Prompt Injection (EPPI)} block to enable efficient cross-interactions between pathology-aware prompts and tokens in an external manner to guide VFM to capture opacity representations well, instead of the widely used internal manner in existing prompt learning methods, thereby substantially reducing computational overhead by lowering redundant interactions between prompts and tokens. Moreover, we propose a plug-and-play adapter, termed Pathology Representation Enhancement (PRE), to dynamically adjust the relative importance of tokens by exploiting priors of non-uniform opacity distributions in cataracts, allowing VFMs to learn informative pathological representations while suppressing less useful ones. In general, our contributions are summarized as follows:
\begin{itemize}
\item Under pre-trained VFMs, we propose a Pathology-Oriented Unified Parameter-Efficient Fine-Tuning framework for automated cataract classification from AS-OCT images, which jointly leverages pathology-aware prompts and cataract-specific pathological characteristics.

% \item We design a novel Efficient Pathology-aware Prompt Injection Block to establish lightweight cross-interactions between pathology-aware prompts and tokens in a unique external manner instead of the widely-used internal manner. Additionally, we develop a Pathology Representation Enhancement module to dynamically adjust the relative significance of tokens by leveraging the non-uniform opacity distribution characteristics of cataracts.

\item We design an Efficient Pathology-aware Prompt Injection Block to establish lightweight bidirectional cross-interactions between pathology-aware prompts and tokens in an external manner, progressively updating prompt representations by aggregating information from cataract-region tokens across layers while reducing computational overhead. Additionally, we develop a Pathology Representation Enhancement module to dynamically adjust the relative significance of tokens by combining token refinement with pathology relevance calibration based on token-wise statistical descriptors.

\item Extensive experiments on three AS-OCT-based cataract datasets demonstrate the effectiveness and generalization capability of POU-PEFT compared with advanced PEFT methods and DNN-based cataract classification methods in terms of classification performance, fairness, and computational efficiency.
\end{itemize}

\section{Related Works}

\subsection{Automated Cataract Classification Via DNNs}

DNNs have achieved promising progress in automated cataract classification across different ophthalmic imaging modalities~\cite{zhang2024mixed,wu2025explainable,9860008}. Wang et al.~\cite{wang2023transformer} introduced a transformer-based knowledge distillation network (TKD-Net) for automated CC classification based on slit-lamp images. Keenan et al.~\cite{keenan2022deeplensnet} proposed DeepLensNet to recognize cataract severity levels. Xu et al.~\cite{xu2019hybrid} applied a local-global CNN model for cataract classification based on fundus images. Junayed et al.~\cite{junayed2021cataractnet} utilized CataractNet for automatic cataract identification. For AS-OCT images, Zhang et al.~\cite{zhang2022attention} applied a region-based integration-and-recalibration network (RIRNet) for automated NC classification. Xiao et al.~\cite{xiao2022novel} developed a local-global spatial attention network for automated CC classification. Gu et al.~\cite{gu2024ranking} proposed an external attention-augmented multi-scale feature calibration network to recognize NC. Wu et al.~\cite{10191292} also proposed a dual-mixed channel-independent network (DMINet) to recognize cataract severity levels.

Despite these advances, these methods still face two major challenges in developing advanced cataract classification models: 1) it remains difficult to acquire a large number of high-quality ophthalmic images for training DNN-based cataract classification models; and 2) training complex DNNs typically requires substantial computational resources, which may be difficult to access in real-world settings. Recently, VFMs have shown strong generalization and knowledge transferability with the aid of PEFT, providing an alternative means to achieve promising cataract classification performance under limited ophthalmic data and constrained computational resources. Additionally, previous works have not fully investigated the knowledge transferability of VFMs for automated cataract classification on AS-OCT images.

\begin{figure*}[t]
\centering
\centerline{\includegraphics[width=0.9\linewidth]{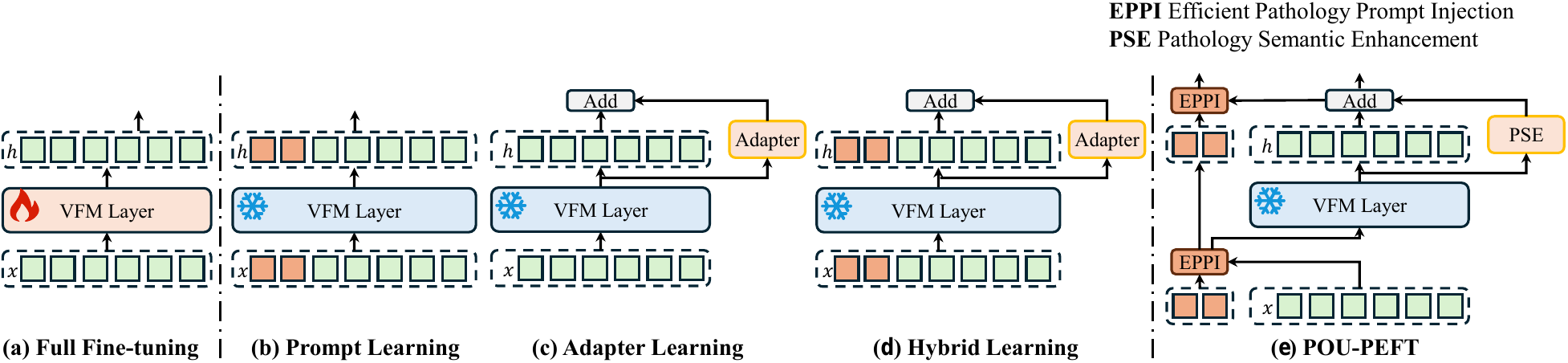}}
\caption{Comparison of five fine-tuning strategies. (a) \textbf{Full Fine-tuning:} All pre-trained parameters of VFMs are updated for downstream tasks. (b) \textbf{Prompt Learning:} VFMs are adapted by introducing learnable visual prompts as additional inputs. (c) \textbf{Adapter Learning:} Lightweight trainable modules are inserted into VFMs for efficient task-specific adaptation. (d) \textbf{Hybrid Learning:} Learnable prompts and lightweight adapters are jointly employed to adapt VFMs to downstream tasks. (e) \textbf{POU-PEFT:} A pathology-oriented PEFT framework that efficiently models interactions between pathology-aware prompts and cataract-region tokens while calibrating pathological relevance for automated cataract classification from AS-OCT images.}
\label{PEFT}
\end{figure*}

\subsection{Medical Parameter-Efficient Fine-Tuning}
PEFT techniques, including prompt learning (e.g., VPT~\cite{jia2022visual}) and adapter learning (e.g., bottleneck adapters~\cite{houlsby2019parameter}), enable efficient adaptation of VFMs to downstream tasks, such as medical image segmentation and disease diagnosis, by introducing learnable visual prompts or lightweight modules without modifying their pre-trained parameters.
Huang et al.~\cite{Huang_2025_ICCV} introduced the cross visual prompt tuning (CVPT) to allow  visual prompts to integrate visual tokens directly with help of a cross-attention module.
In adapter learning, Hu et al.~\cite{hu2024lga} introduced the language-guided adapter (LGA) to extend the Segment Anything Model (SAM) for medical image segmentation. Similarly, Mishra et al.~\cite{mishra2024efficient} proposed the efficient convolutional adapter (EC-Adapter) for medical visual question answering with minimal parameter overhead. Zhao et al.~\cite{ZHAO2025112194} applied a token pyramid pooling-driven style adapter to transfer pre-trained feature representations from VFMs to task-specific feature representations.
Apart from independent prompt learning and adapter learning methods, several hybrid methods have combined them to tackle medical image analysis. Med-SAM adapter~\cite{wu2025medical} combined visual prompts with a hyper-prompting adapter for medical image segmentation. PSAM~\cite{wen2024psam} integrated prompt-based guidance with adapter-based adaptation to customize SAM for medical image segmentation. MediCLIP~\cite{zhang2024mediclip} combined learnable text prompts with visual adapters for few-shot medical image anomaly detection and localization. MadCLIP~\cite{shiri2025madclip} integrated learnable text prompts with visual adapters for medical image anomaly classification and segmentation.

However, these hybrid methods mainly focus on segmentation and anomaly detection, with limited consideration of efficient prompt interactions and cataract-specific regional opacity variations. Compared with the closely related methods CVPT~\cite{Huang_2025_ICCV} and TPDSAL~\cite{ZHAO2025112194}, our POU-PEFT introduces bidirectional prompt--token interactions to progressively update prompt representations across layers, and employs token-wise statistical descriptors and adaptive weighting to capture regional opacity variations in cataract images. These complementary designs facilitate pathology-relevant representation learning for AS-OCT-based cataract classification.

\subsection{Fairness in Medical Image Classification}

Fairness in medical image classification can be considered from two perspectives: demographic fairness and predictive calibration fairness. Demographic fairness concerns whether a model maintains consistent predictive performance across population subgroups, such as different age and sex groups. This is particularly important for cataract classification because cataract is strongly age-related, while clinical datasets may differ in demographic and disease-grade distributions~\cite{hashemi2020global}. Moreover, as PEFT freezes most pre-trained parameters, demographic biases inherited from pre-training may remain during downstream adaptation~\cite{dutt2024fairtune,jin2024fairmedfm,10871930}. Therefore, aggregate performance alone may not fully reflect model performance across different patient populations.
Predictive calibration fairness concerns the consistency between predicted confidence and actual prediction correctness. ECE is used to evaluate predictive calibration, whereas AUC measures the discriminative ability of a model. These metrics provide complementary evaluations because a high AUC does not necessarily correspond to a low ECE~\cite{jin2024fairmedfm,yang2024limits}. Since PEFT updates only a small subset of parameters, its predictive calibration on cataract data also requires evaluation. Therefore, both demographic performance and predictive calibration should be considered when evaluating the fairness and reliability of POU-PEFT for cataract classification.

\section{Methodology}
% \begin{figure*}[t]
% 	\centering
% \centerline{\includegraphics[width=0.85\linewidth]{image/frame.pdf}}
% \caption{(a) The general pathology-oriented unified parameter-efficient fine-tuning (POU-PEFT) framework for automated cataract classification from AS-OCT images by taking the VFM as backbone. (b) Efficient Pathology-aware Prompt Injection (EPPI) block injects visual prompts into VFMs by constructing the efficient cross-interactions among visual prompts and tokens in an external manner. (c) Pathology Representation Enhancement (PRE) module dynamically modifies the relative significance of tokens by fully exploiting the cataract's non-uniform opacity pathology distributions.}
% \label{frame}
% \end{figure*}

\begin{figure*}[t]
	\centering
\centerline{\includegraphics[width=0.85\linewidth]{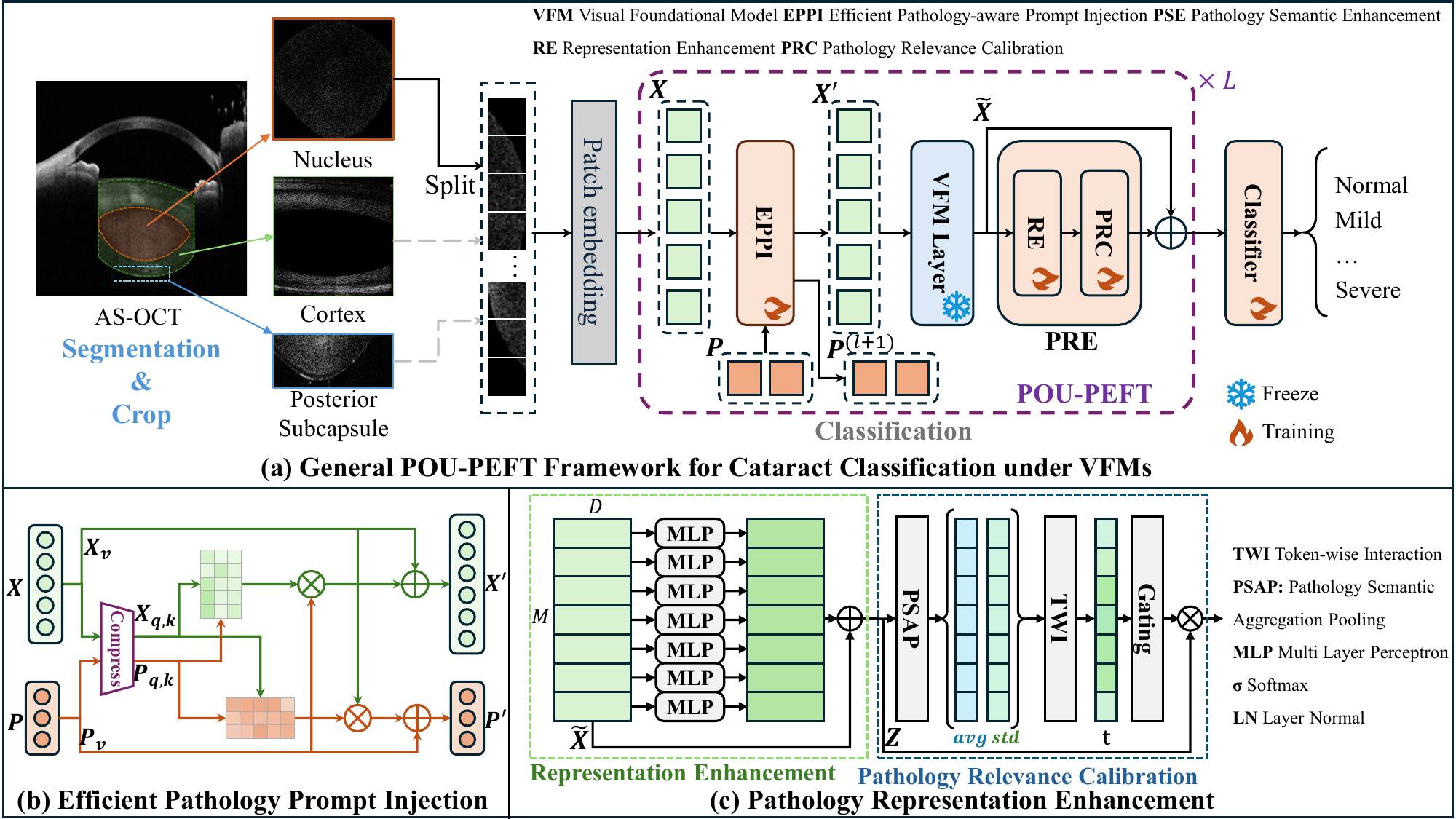}}
\caption{Overview of the proposed pathology-oriented unified parameter-efficient fine-tuning (POU-PEFT) framework for automated cataract classification from AS-OCT images. (a) The overall architecture of POU-PEFT, which adopts a pre-trained vision foundation model (VFM) as the backbone and jointly incorporates pathology-aware prompt learning and pathology-guided adapter learning for cataract classification. (b) The Efficient Pathology-aware Prompt Injection (EPPI) block performs prompt-token interactions in an external manner, enabling efficient visual prompt injection with reduced computational overhead. (c) The Pathology Representation Enhancement (PRE) module adaptively reweights token representations according to the non-uniform opacity distribution characteristics of cataracts, thereby enhancing pathology-relevant features for classification.}
\label{frame}
\end{figure*}

\subsection{Revisiting Adapter Learning and Prompt Learning for VFMs}
Traditional full fine-tuning (FFT) paradigm updates all pre-trained parameters of VFMs for a downstream task, as illustrated in Fig.~\ref{PEFT}(a). Let $\theta$ denote the pre-trained parameters of VFMs and $\mathcal{L}_{\text{task}}$ denote the loss function for the target task. The optimization objective can be formulated as:
\begin{equation}
\theta^* = \arg\min_{\theta} \mathcal{L}_{\text{task}}(f(x; \theta), y),
\label{eq1}
\end{equation}
where $(x, y)$ are the input-output pairs. 
As the number of pre-trained parameters in VFMs continues to increase, FFT usually incurs substantial computational and memory costs. These limitations hinder the practical deployment of VFMs for automated cataract classification. To address this issue, parameter-efficient fine-tuning (PEFT) provides a scalable and efficient alternative for adapting VFMs to downstream cataract classification tasks. Among existing PEFT approaches, prompt learning and adapter learning are two representative paradigms. In the following, we briefly revisit their underlying mechanisms, advantages, and limitations.

\textbf{Prompt learning.} Prompt learning adapts VFMs to downstream tasks by introducing a small set of learnable visual prompts into the input sequence or intermediate layers, while keeping the pre-trained VFM parameters frozen. Given the pre-trained VFM with input patch embeddings $\mathbf{X} \in \mathbb{R}^{N \times D}$, a set of $K$ visual prompts $\mathbf{P} = \{ \mathbf{s}_k \}_{k=1}^{K} \in \mathbb{R}^{K \times D}$ is prepended to form the modified inputs $\mathbf{X}' = [\mathbf{P}; \mathbf{X}]$. For example, at the $l$-th VFM layer, the feedforward process is computed as:
\begin{equation}
[\mathbf{P}_{l+1}, \mathbf{X}_{l+1}] = \text{VFMLayer}_l([\mathbf{P}_{l}, \mathbf{X}_{l}]).
\label{eq2}
\end{equation}

As presented in Fig.~\ref{PEFT}(b), only the visual prompts and a lightweight classifier head are updated during training stage, substantially reducing the total number of tunable parameters.
% However, injecting visual prompts into layers of VFMs brings quadratically computational overhead ($O(n^2)$) with the visual prompt number increase by replacing parts of visual prompts. This is mainly because previous prompt learning methods often construct cross-interactions among visual prompts and tokens in an internal manner.
However, injecting visual prompts into VFM layers increases the computational cost of self-attention as the number of visual prompts grows, with quadratic complexity in the total sequence length. This is mainly because previous prompt learning methods often construct cross-interactions between visual prompts and tokens in an internal manner.

\textbf{Adapter learning.}
It typically inserts lightweight trainable modules into specific layers of VFMs, termed as \textit{adapters}, while keeping their pre-trained parameters frozen, as illustrated in Fig.~\ref{PEFT}(c).
Similarly,  at the $l$-th layer of VFMs, the feature representation propagation through the adapter is formulated as:
\begin{equation}
\mathbf{X}_{l+1} = \text{Adapter}(\text{VFMLayer}_l(\mathbf{X}_l))+\text{VFMLayer}_l(\mathbf{X}_l),
\label{eq3}
\end{equation}
where $\text{VFMLayer}_l$ denotes the original operation of the $l$-th transformer layer (e.g., multi-head self-attention mechanism and MLP), and $\text{Adapter}_l$ is the adapter module inserted after $\text{VFMLayer}_l$.
A classical adapter adopts a bottleneck architecture, projecting the feature dimension from $D$ to a lower dimension $d$, followed by a non-linearity and an up-projection:
\begin{equation}
\text{Adapter}_{Bottleneck}(\mathbf{X}) = \text{MLP}_{\text{up}}(\sigma(\text{MLP}_{\text{down}}(\mathbf{X}))),
\label{eq4}
\end{equation}
where $\text{MLP}_{\text{down}}: \mathbb{R}^{D} \rightarrow \mathbb{R}^{d}$ and $\text{MLP}_{\text{up}}: \mathbb{R}^{d} \rightarrow \mathbb{R}^{D}$, and $\sigma$ denotes a non-linear activation function, e.g., ReLU. 
Although adapter learning methods have successfully transferred VFMs to specific downstream tasks by increasing minimal trainable parameters and low memory overhead, they often struggle to capture informative pathology representations of diseases without explicitly exploring pathology-specific characteristics in cataract classification.

\textbf{Hybrid learning.}
Hybrid learning jointly incorporates learnable prompts and lightweight adapters to leverage their complementary adaptation capabilities, as illustrated in Fig.~\ref{PEFT}(d). At the $l$-th VFM layer, a typical hybrid learning process is formulated as:
\begin{equation}
\begin{aligned}
[\mathbf{P}_{l+1},\widetilde{\mathbf{X}}_{l+1}]
&=\text{VFMLayer}_l([\mathbf{P}_l;\mathbf{X}_l]),\\
\mathbf{X}_{l+1}
&=\widetilde{\mathbf{X}}_{l+1}+\text{Adapter}_l(\widetilde{\mathbf{X}}_{l+1}).
\end{aligned}
\label{eq5-1}
\end{equation}
The pre-trained VFM parameters remain frozen, while the prompts, adapters, and classifier head are jointly optimized. However, conventional hybrid methods generally combine the two paradigms directly, retaining the internal prompt--token interaction overhead while insufficiently exploiting cataract-specific pathological characteristics. These limitations motivate the proposed POU-PEFT framework shown in Fig.~\ref{PEFT}(e).

% \textbf{Pathology-Oriented Unified Parameter-Efficient Fine-Tuning.}

To overcome these limitations of prompt learning and adapter learning methods, we propose a unified framework, Pathology-oriented Unified Parameter-Efficient Fine-Tuning (POU-PEFT), which fully leverages the merits of cataract’s pathology-aware prompts and pathology characteristics effectively. As illustrated in Fig.~\ref{PEFT}(e), different from current prompt learning methods, our \textbf{POU-PEFT} constructs efficient cross-interactions among pathology-aware prompts and tokens via \textbf{Efficient Pathology-aware Prompt Injection (EPPI)} block in the external manner. That is, EPPI processes the pathology-aware prompts and tokens separately instead of concatenating them for joint processing, which substantially decreases computational overhead. 
\begin{equation}
\mathbf{P}_{l+1}, \mathbf{X'}_l = \text{EPPI}_l(\mathbf{P}_l, \mathbf{X}_l), \quad \mathbf{\tilde{X}}_l = \text{VFMLayer}_l(\mathbf{X'}_l).
\label{eq5-2}
\end{equation}

In parallel, POU-PEFT introduces a novel \textbf{Pathology Representation Enhancement (PRE)} module that adaptively modulates the relative significance of tokens through two complementary operators by mining the potential of pathology characteristic: a \textbf{Representation Enhancement (RE)} operator for token refinement and a \textbf{Pathology Relevance Calibration (PRC)} operator for relevance-aware weighting:
\begin{equation}
\mathbf{Z}_l = RE(\mathbf{\tilde{X}}_l), \quad \mathbf{X}_{l+1} = \text{PRE}(\mathbf{Z}_l) = \mathbf{Z}_l + \text{PRC}(\mathbf{Z}_l) \odot \mathbf{Z}_l.
\label{eq6}
\end{equation}

In the training stage, our POU-PEFT updates only the tokens in the EPPI block and the parameters of the PRE module by following the  previous PEFT paradigm.

\subsection{Pathology-Oriented Unified Parameter-Efficient Fine-Tuning}

\subsubsection{General POU-PEFT framework for automated cataract classification}
Fig.~\ref{frame}(a) illustrates the general framework of our POU-PEFT for automated cataract classification based on AS-OCT images by adopting a pre-trained VFM as the backbone. For automated cataract classification based on AS-OCT images, lens structure segmentation is a necessary preprocessing step~\cite{xiao2024mm}, because NC, CC, and PSC correspond to opacity in the nucleus, cortex, and posterior subcapsule, respectively. Accordingly, we employ our previously developed MM-UNet to segment these three sub-lens structures and extract the corresponding ROIs. Notably, MM-UNet is applied independently as a shared preprocessing model, and all compared methods use the ROIs generated through the same procedure. These three regions are then divided into patches and embedded as image tokens. Subsequently, the POU-PEFT framework fine-tunes the VFM to produce final cataract classification results (e.g., Normal, Mild, Severe) by freezing all pre-trained parameters. We optimize the tunable parameters of POU-PEFT using the standard cross-entropy loss. Our POU-PEFT comprises two main components: EPPI block and PRE module, which are detailed in the following subsections.

\subsubsection{Efficient Pathology-aware Prompt Injection Block}
Previous prompt learning methods usually build the cross-interactions among the visual prompts and tokens in an internal manner. This cross-interaction mode easily increases the computational overhead with the growth of the visual prompt number. To address this issue, we propose the EPPI block to construct the efficient and adaptive cross-interactions among pathology-aware prompts and tokens in an external manner. That is, EPPI block processes prompts and tokens separately, which significantly cuts down their redundant cross-interactions for reducing the computational overhead.
As illustrated in Fig.~\ref{frame}(b), EPPI refines token representations and updates pathology-aware prompt representations through efficient bidirectional interactions.
Given \( K \) visual prompts \( \mathbf{P} = \{\mathbf{p}_k\}_{k=1}^{K} \) and \( M \) tokens (patch embeddings) \( \mathbf{X} = \{\mathbf{x}_m\}_{m=1}^{M} \), EPPI first projects the image token set and pathology-aware prompt set into a lower-dimensional space to obtain the query tensors $\mathbf{X}_q$, $\mathbf{P}_q$ and key tensors $\mathbf{X}_k$, $\mathbf{P}_k$ through the compress operation, thereby reducing computational overhead:
\begin{equation}
\mathbf{X}_q, \mathbf{X}_k = \text{compress}( \mathbf{X}),\quad \mathbf{X}_v = \mathbf{X},
\label{eq7}
\end{equation}
\begin{equation}
 \mathbf{P}_q, \mathbf{P}_k = \text{compress} (\mathbf{P}),\quad \mathbf{P}_v = \mathbf{P},
 \label{eq8}
\end{equation}
where the shared projection matrix $\mathbf{W}_{\text{proj}} \in \mathbb{R}^{D \times \frac{D}{4}}$ is used to reduce the dimensionality of $\mathbf{X}$ and $\mathbf{P}$.
Next, we construct an adaptive interaction operator to inject embedded pathology-aware prompts into tokens:
\begin{equation}
\mathbf{X'} = LayerNorm(\text{Softmax}\left( \frac{\mathbf{X}_q \mathbf{P}_k^\top}{\sqrt{d_k}} \right) \mathbf{P}_v ) + \mathbf{X},
\end{equation}
where $\mathbf{X'} \in \mathbb{R}^{M \times D}$ denotes the enhanced tokens. Simultaneously, the pathology-aware prompts are updated via a symmetric interaction with  embedded tokens:
\begin{equation}
\mathbf{P}_{(l+1)} = LayerNorm(\text{Softmax}\left( \frac{\mathbf{P}_q \mathbf{X}_k^\top}{\sqrt{d_k}} \right) \mathbf{X}_v )+\mathbf{P}.
\end{equation}

% Under the above efficient cross-interaction scheme, EPPI infuses pathology-aware prompt representations and token representations to each other and dynamically refines their corresponding representations, which is helpful to capture cataract-specific representations.

% Under the above efficient cross-interaction scheme, EPPI progressively aggregates cataract-related opacity information from the image tokens into the prompts. 
Through bidirectional interactions, EPPI progressively updates the learnable prompts by aggregating helpful representations from cataract-region tokens. Under cataract-grading supervision, the prompts implicitly learn pathology-related representations, which are subsequently used to refine image tokens for cataract classification.

\textbf{Complexity Analysis.} This section analyzes the computational efficiency advantages of the proposed EPPI over classical prompt learning methods, e.g., VPT~\cite{jia2022visual}. The primary rationale behind the superiority is that computational complexity of existing prompt learning methods is $\mathcal{O}((M + K)^2 \cdot D)$ due to the internal cross-interaction mode. In contrast, EPPI \textbf{reduces the dependency on $K$ to linear}, lowering the complexity to $\mathcal{O}((M^2 + M \cdot K) \cdot D)$ by eliminating the redundant $K^2$ term.

\subsubsection{Pathology Representation Enhancement Module}
To achieve the goal of guiding VFMs to capture significant pathology-relevant tokens effectively, this paper develops a Pathology Representation Enhancement (PRE) module to adjust the relative significance of tokens, by fully exploiting the cataract's non-uniform opacity pathology distribution priors. As depicted in Fig.~\ref{frame}(c), PRE comprises two main components: Representation Enhancement (RE) and Pathology Relevance Calibration (PRC).

\textbf{Representation Enhancement.}
Given the input tokens $\mathbf{\tilde{X}} \in \mathbb{R}^{M \times D}$, where $M$ is the number of tokens and $D$ is the embedding dimension, PRE first employs a Representation Enhancement (RE) operator to enhance diversities of  token representations in a token-independent manner as follows:
\begin{equation}
\mathbf{Z}_i = \text{MLP}(\mathbf{\tilde{X}}_i)+\mathbf{\tilde{X}}_i, \quad i =1,\dots,M,
\label{eq11}
\end{equation}
where $\mathbf{\tilde{X}}_i\in\mathbb{R}^{D}$ represents the $i$-th token, and $\mathbf{Z}_i\in\mathbb{R}^{D}$ denotes the corresponding enhanced image token.
In the RE operator, each token is processed through a shared MLP layer, resulting in linear computational complexity with respect to the number of tokens.

\textbf{Pathology Relevance Calibration.}
Following the RE operator, PRE applies a well-designed Pathology Relevance Calibration (PRC) operator to produce calibration weights for the corresponding tokens. To characterize feature-level heterogeneity associated with the non-uniform opacity distribution of cataracts, PRC first employs the Pathology Semantic Aggregation Pooling (PSAP) operation to independently generate Avg and Std descriptors for each image token, thereby retaining the token dimension and spatial correspondence:
\begin{equation}
\textbf{T} = PSAP(\mathbf{Z})= [Std, Avg], \quad \textbf{T} \in \mathbb{R}^{M \times 2},
\end{equation}
\begin{equation}
\boldsymbol{Avg}_i = \frac{1}{D} \sum_{j=1}^{D} z_{i,j}, \quad \boldsymbol{Avg} \in \mathbb{R}^{M},
\end{equation}
\begin{equation}
\boldsymbol{Std}_i = \sqrt{\frac{1}{D} \sum_{j=1}^{D} (z_{i,j}-\boldsymbol{Avg}_i)^2}, \quad \boldsymbol{Std} \in \mathbb{R}^{M},
\end{equation}
where $\boldsymbol{\mathrm{Avg}}_i$ and $\boldsymbol{\mathrm{Std}}_i$ represent the average and standard deviation descriptors of the $i$-th token, which are then concatenated to obtain the token-wise descriptor $\mathbf{T}$.
Then, the descriptor $\mathbf{T}$ is fed into a Token-Wise Interaction (TWI) operation to generate relative weights for each token with a  $1 \times 7$ convolution operation:
\begin{equation}
\textbf{t} =  \text{TWI}(\mathbf{T}) = Conv_{1\times7}(\mathbf{T}), \quad \textbf{t} \in \mathbb{R}^{M }.
\end{equation}

Next, a gating layer is applied  to transform the relative weights for generating calibration weights. Specifically, we adopt a $Sigmoid$ as the gating mechanism, which is formulated as:
\begin{equation}
\mathbf{w} = Gating(\mathbf{t}) = \frac{1}{1 + e^{-\mathbf{t}}}.
\end{equation}

Finally, the calibration weights $\mathbf{w}$ are applied to modulate the tokens $\mathbf{Z} = \{\mathbf{z}_m\}_{m=1}^{M}$ in an element-wise manner:
\begin{equation}
\mathbf{X}_{(l+1)} = \mathbf{Z} + \mathbf{w} \odot\mathbf{Z}, 
\end{equation}

% The PRC operator enables PRE to amplify localized pathology semantics, guiding VFMs to focus on informative token representations while suppressing redundant ones.
% To investigate the effectiveness, fairness and efficiency of the proposed POU-PEFT framework, this study utilizes three distinct AS-OCT datasets corresponding to nuclear cataract (CASIA2-NC), cortical cataract (CASIA2-CC), and posterior subcapsular cataract (CASIA2-PSC). A summary of these datasets is presented in Table~\ref{cataract_dataset}, with detailed descriptions provided below.

\section{Experiments and Result Analysis}
\subsection{Experiments}

\subsubsection{Datasets}

To comprehensively evaluate the classification performance, demographic fairness, and computational efficiency of POU-PEFT, we used three private AS-OCT datasets for nuclear cataract (NC), cortical cataract (CC), and posterior subcapsular cataract (PSC) grading. In addition, three independent out-of-distribution (OOD) test sets were included to assess cross-domain robustness and clinical generalizability under distribution shifts. All images were acquired using the CASIA2 AS-OCT system (Tomey Corporation, Nagoya, Japan) under the Lens ring-scan protocol, with an original resolution of $1866 \times 2133$ pixels, an approximately $14.0 \times 16.0$ mm in vivo field of view, and an isotropic pixel spacing of approximately $7.50~\mu$m/pixel. Each dataset was partitioned at the patient level with consideration of class distributions, ensuring that images from the same patient were assigned exclusively to one subset while approximately preserving the original severity distribution. The validation sets were used for model selection, whereas the test sets remained unseen throughout model development. The collection and use of these datasets were approved by the institutional medical ethics committee and conducted in accordance with the Declaration of Helsinki, with all images and associated clinical information fully anonymized before analysis. Detailed dataset distributions are provided in Table~\ref{cataract_dataset}.

\textbf{CASIA2-NC:} The CASIA2-NC dataset contains 19,488 AS-OCT images categorized into four nuclear cataract severity levels: normal, mild, moderate, and severe. The labels were determined by experienced ophthalmologists according to the opacity severity of the lens nucleus. The dataset was divided into patient-disjoint training, validation, and testing subsets. The training subset contains 11,972 images, with 2,893/2,702/3,866/2,511 images in the four severity levels, respectively. The validation subset contains 3,771 images, distributed as 1,031/1,172/819/749, and the testing subset contains 3,745 images, distributed as 967/968/793/1,017.

\textbf{CASIA2-CC:} The CASIA2-CC dataset comprises 6,545 AS-OCT images categorized into three cortical cataract severity levels: normal, mild, and severe. The grading was performed by experienced ophthalmologists based on the extent and severity of cortical opacity. The dataset was divided at the patient level into a training subset of 3,969 images (2,171/841/957), a validation subset of 1,271 images (655/328/288), and a testing subset of 1,305 images (703/324/278).

\textbf{CASIA2-PSC:} The CASIA2-PSC dataset comprises 6,852 AS-OCT images categorized into three posterior subcapsular cataract severity levels: normal, mild, and severe. The grading was performed by experienced ophthalmologists based on the extent and severity of posterior subcapsular opacity. The dataset was divided at the patient level into a training subset of 3,835 images (1,583/1,216/1,036), a validation subset of 922 images (588/224/110), and a testing subset of 2,095 images (1,023/544/528).

\textbf{OOD test sets:}
To further assess the generalizability of POU-PEFT under distribution shifts, we assembled three independent out-of-distribution (OOD) test sets for NC, CC, and PSC grading. These external samples were not involved in model training, validation, or hyperparameter selection. The OOD test sets consist exclusively of cataract-positive cases and reflect a cataract referral setting in which patients had already been identified as having cataract and were referred for further severity assessment. Therefore, normal cases were not included, and the evaluation focused on severity discrimination among cataract-positive cases. The NC OOD test set contains 1,509 images categorized into three nuclear cataract severity levels: mild (435), moderate (627), and severe (447). The CC OOD test set contains 1,227 images categorized into two cortical cataract severity levels: mild (564) and severe (663). The PSC OOD test set contains 270 images categorized into two posterior subcapsular cataract severity levels: mild (105) and severe (165). Compared with the internal test sets, these OOD test sets introduce differences in patient populations and image distributions, together with a class-distribution shift caused by the absence of normal cases. They therefore provide a challenging setting for evaluating external generalization.

% \begin{table}[ht]
% \centering
% \caption{Details of the three private AS-OCT-based cataract datasets. All subsets are mutually exclusive at the patient level.}
% \label{cataract_dataset}
% \renewcommand{\arraystretch}{1.35}
% \begin{tabular}{c|c|c|c}
% \hline
% \textbf{Dataset} & \textbf{Subset} & \textbf{Total} & \textbf{Per-class distribution} \\
% \hline
% \multirow{3}{*}{CASIA2-NC}
%   & Train & 11,972 & 2,893 / 2,702 / 3,866 / 2,511 \\
%   & Validation & 3,771 & 1,031 / 1,172 / 819 / 749 \\
%   & Test & 3,745 & 967 / 968 / 793 / 1,017 \\
% \cline{2-4}
%   & Total & 19,488 & 4,891 / 4,842 / 5,478 / 4,277 \\
% \hline
% \multirow{3}{*}{CASIA2-CC}
%   & Train & 3,969 & 2,171 / 841 / 957 \\
%   & Validation & 1,271 & 655 / 328 / 288 \\
%   & Test & 1,305 & 703 / 324 / 278 \\
% \cline{2-4}
%   & Total & 6,545 & 3,529 / 1,493 / 1,523 \\
% \hline
% \multirow{3}{*}{CASIA2-PSC}
%   & Train & 3,835 & 1,583 / 1,216 / 1,036 \\
%   & Validation & 922 & 588 / 224 / 110 \\
%   & Test & 2,095 & 1,023 / 544 / 528 \\
% \cline{2-4}
%   & Total & 6,852 & 3,194 / 1,984 / 1,674 \\
% \hline
% \end{tabular}
% \end{table}

\begin{table}[ht]
\centering
\caption{Details of the three private AS-OCT cataract datasets and the corresponding independent OOD test sets. The training, validation, and testing subsets are mutually exclusive at the patient level.}
\label{cataract_dataset}
\renewcommand{\arraystretch}{1.35}
\resizebox{\columnwidth}{!}{
\begin{tabular}{c|c|c|c}
\hline
\textbf{Dataset} & \textbf{Subset} & \textbf{Total} & \textbf{Per-class distribution} \\
\hline
\multirow{4}{*}{CASIA2-NC}
  & Train      & 11,972 & 2,893 / 2,702 / 3,866 / 2,511 \\
  & Validation & 3,771  & 1,031 / 1,172 / 819 / 749 \\
  & Test       & 3,745  & 967 / 968 / 793 / 1,017 \\
\cline{2-4}
  & OOD Test   & 1,509  & 0 / 435 / 627 / 447 \\
\hline
\multirow{4}{*}{CASIA2-CC}
  & Train      & 3,969 & 2,171 / 841 / 957 \\
  & Validation & 1,271 & 655 / 328 / 288 \\
  & Test       & 1,305 & 703 / 324 / 278 \\
\cline{2-4}
  & OOD Test   & 1,227 & 0 / 564 / 663 \\
\hline
\multirow{4}{*}{CASIA2-PSC}
  & Train      & 3,835 & 1,583 / 1,216 / 1,036 \\
  & Validation & 922   & 588 / 224 / 110 \\
  & Test       & 2,095 & 1,023 / 544 / 528 \\
\cline{2-4}
  & OOD Test   & 270   & 0 / 105 / 165 \\
\hline
\end{tabular}
}
\end{table}

\subsubsection{Evaluation metrics}
This paper evaluates all methods in terms of classification performance, fairness, and computational efficiency. Classification metrics include accuracy (ACC), F1 score (F1), and Cohen's kappa (Kappa)~\cite{zhang2022attention}. For demographic fairness, we report the subgroup disparity and equity-scaled metric for $\mathcal{M}\in\{\mathrm{ACC},\mathrm{F1}\}$:
\begin{equation}
\Delta\mathcal{M}=\sum_{g\in\mathcal{G}}
\left|\mathcal{M}_{\mathrm{overall}}-\mathcal{M}_{g}\right|,
\end{equation}
\begin{equation}
\mathrm{ES}\text{-}\mathcal{M}
=\frac{\mathcal{M}_{\mathrm{overall}}}{1+\Delta\mathcal{M}},
\end{equation}
where $\mathcal{G}$ denotes the demographic subgroups. A lower $\Delta\mathcal{M}$ and a higher ES-$\mathcal{M}$ indicate better fairness. Expected calibration error (ECE) and area under the ROC curve (AUC) are additionally used to assess calibration and discrimination, respectively. Computational efficiency is evaluated using the number of parameters (Params) and floating-point operations (FLOPs).

\subsubsection{Comparison Methods}
We compare the proposed POU-PEFT framework with several popular fine-tuning strategies for vision foundation models (VFMs).  Specifically, POU-PEFT is compared with full fine-tuning and representative PEFT methods, including Head Tuning~\cite{kornblith2019better}, Bias Tuning~\cite{ravfogel2021bitfit}, LoRA~\cite{hu2022lora}, Prompt Learning~\cite{jia2022visual}, and Adapter Learning~\cite{houlsby2019parameter}. Three representative hybrid Prompt and Adapter methods, including Med-SAM Adapter (MSA)~\cite{wu2025medical}, MediCLIP~\cite{zhang2024mediclip}, and MadCLIP~\cite{shiri2025madclip}. Furthermore, we include several recent PEFT methods, including FreqFiT~\cite{ly2025freqfit}, DA-VPT~\cite{ren2025davpt}, AOFT~\cite{yang2025aoft} and EPT~\cite{zu2024embedded}, as well as recent cataract classification methods, including EMRR~\cite{wu2025explainable} and MMNet-Cls~\cite{hu2026mmnet}. In addition, all compared fine-tuning methods are evaluated using RETFound as a common ophthalmic foundation model backbone to assess the applicability of POU-PEFT to domain-specific VFMs.

\subsubsection{Experimental Settings}
We implement POU-PEFT and all competing fine-tuning baselines in PyTorch. All experiments are conducted on a single NVIDIA A6000 GPU with 48 GB memory. Pre-trained Swin-T and RETFound are used as the backbone. The batch size is set to 32, and all models are trained for 60 epochs. Each input AS-OCT image is resized to 224$\times$224. Standard data augmentation strategies, including random affine transformations, random cropping, and random flipping, are applied to the training set. The initial learning rate is set to 0.005, with a linear warm-up during the first 10 epochs. We use stochastic gradient descent (SGD) with a momentum of 0.9 and a weight decay of $1\times10^{-4}$ to optimize the tunable parameters.

\subsection{Comparison with State-of-the-Art Methods}
We compare POU-PEFT with full fine-tuning method and SOTA PEFT methods: Head Tuning~\cite{kornblith2019better}, Bias Tuning~\cite{ravfogel2021bitfit}, LoRA~\cite{hu2022lora}, Prompt Learning~\cite{jia2022visual}, and Adapter Learning~\cite{houlsby2019parameter}.

\subsubsection{Cataract Classification Performance with Fine-Tuning Methods on Swin-T}

Table~\ref{tab:nc_cc_psc} compares POU-PEFT with full fine-tuning, representative PEFT methods, and hybrid prompt-and-adapter methods on the CASIA2-NC, CASIA2-CC, and CASIA2-PSC datasets using Swin-T as the common backbone. All methods are evaluated under the same data partitions and training protocol in terms of fine-tuning scope, computational efficiency, classification performance, calibration, and discrimination.

POU-PEFT achieves the best classification performance across the three datasets. On CASIA2-NC, it achieves an ACC of 80.45\%, an F1-score of 76.30\%, and a Kappa of 73.66\%, outperforming the strongest conventional PEFT baselines by 9.61\%, 10.59\%, and 12.95\%, respectively. On CASIA2-CC, POU-PEFT achieves an ACC of 85.06\%, an F1-score of 81.08\%, and a Kappa of 74.34\%, corresponding to improvements of 9.35\%, 13.41\%, and 15.84\%, respectively. On CASIA2-PSC, it achieves an ACC of 74.46\%, an F1-score of 67.98\%, and a Kappa of 58.49\%, exceeding the strongest conventional PEFT baselines by 6.20\%, 8.16\%, and 10.75\%, respectively.

Compared with the representative hybrid methods, including MSA, MediCLIP, and MadCLIP, POU-PEFT also achieves superior classification performance. Specifically, it improves ACC by 2.91\%, 4.22\%, and 2.05\% over the strongest hybrid baseline on NC, CC, and PSC, respectively, while also achieving the highest F1-score and Kappa. These results suggest that directly combining prompt and adapter branches may not sufficiently exploit cataract-specific information. In contrast, EPPI and PRE facilitate effective pathology-aware prompt--token interaction and pathology-relevant representation enhancement.

POU-PEFT requires only 3.57 M tunable parameters, representing a 95.88\% reduction compared with full fine-tuning, and reduces peak training memory from 2362 MB to 2111 MB. Although the additional EPPI and PRE operations introduce moderate inference overhead compared with full fine-tuning, POU-PEFT remains substantially more efficient than conventional prompt tuning in terms of training memory, inference FLOPs, latency, and peak memory.

Regarding calibration and discrimination, POU-PEFT achieves the lowest ECE values of 6.14\%, 1.64\%, and 6.36\%, together with the highest AUC values of 87.12\%, 87.12\%, and 85.62\% on NC, CC, and PSC, respectively. Overall, these results demonstrate that POU-PEFT provides a favorable balance among classification performance, parameter efficiency, predictive calibration, and discriminative ability for AS-OCT-based cataract classification.

\begin{table*}[t]
\caption{Comparison of fine-tuning methods on the CASIA2-NC, CASIA2-CC, and CASIA2-PSC datasets using Swin-T pre-trained on ImageNet-21K. All methods are evaluated in terms of fine-tuning scope, computational efficiency, cataract classification performance, and reliability.}
\label{tab:nc_cc_psc}
\centering

% Reduce horizontal spacing to improve readability after adding training memory.
\setlength{\tabcolsep}{2.5pt}
\renewcommand{\arraystretch}{1.08}

\resizebox{\textwidth}{!}{%
\begin{tabular}{c|c|ccc|ccc|c|ccc|ccc|cc}
\hline
\multirow[c]{2}{*}{\textbf{Task}}
& \multirow[c]{2}{*}{\textbf{Method}}
& \multicolumn{3}{c|}{\textbf{Fine-tuning Scope}}
& \multicolumn{7}{c|}{\textbf{Computational Efficiency}}
& \multicolumn{3}{c|}{\textbf{Cataract Classification}}
& \multicolumn{2}{c}{\textbf{Reliability}} \\
\cline{3-5}\cline{6-12}\cline{13-15}\cline{16-17}

& 
& \makecell[c]{Input}
& \makecell[c]{Backbone}
& \makecell[c]{Head}
& \makecell[c]{Total Params\\(M)$\downarrow$}
& \makecell[c]{Tuned Params\\(M)$\downarrow$}
& \makecell[c]{Extra Params\\(M)$\downarrow$}
& \makecell[c]{Train Mem.\\(MB)$\downarrow$}
& \makecell[c]{Infer. FLOPs\\(G)$\downarrow$}
& \makecell[c]{Infer. Latency\\(ms/img)$\downarrow$}
& \makecell[c]{Infer. Mem.\\(MB)$\downarrow$}
& \makecell[c]{ACC$\uparrow$}
& \makecell[c]{F1$\uparrow$}
& \makecell[c]{Kappa$\uparrow$}
& \makecell[c]{ECE$\downarrow$}
& \makecell[c]{AUC$\uparrow$} \\
\hline

% ==================== NC ====================
\multirow{10}{*}{\textbf{NC}}
& Full
& \ding{51} & \ding{51} & \ding{51}
& 86.75 & 86.75 & -- & 2362 & 15.47 & 2.31 & 1095
& 68.68 & 59.23 & 57.55 & 8.39 & 83.50 \\

& Head \cite{kornblith2019better}
& & & \ding{51}
& 86.75 & $<$0.01 & -- & 1095 & 15.47 & 2.32 & 1095
& 67.26 & 57.51 & 55.60 & 17.10 & 80.94 \\

& Adapter \cite{houlsby2019parameter}
& & \ding{51}& \ding{51}
& 88.50 & 1.76 & 1.76 & 1708 & 15.78 & 2.47 & 1102
& 69.40 & 50.56 & 58.56 & 7.37 & 82.30 \\

& Bias \cite{ravfogel2021bitfit}
& & \ding{51} & \ding{51}
& 86.75 & 0.20 & -- & 1691 & 15.47 & 2.33 & 1095
& 70.84 & 65.71 & 60.71 & 11.49 & 84.37 \\

& LoRA \cite{hu2022lora}
& & \ding{51} & \ding{51}
& 86.75 & -- & -- & 1703 & 15.47 & 2.33 & 1096
& 68.36 & 57.76 & 57.06 & 16.57 & 82.33 \\

& Prompt \cite{jia2022visual}
& \ding{51} & & \ding{51}
& 87.05 & 0.31 & 0.31 & 4677 & 34.40 & 6.37 & 2798
& 66.46 & 58.95 & 54.68 & 14.92 & 85.79 \\

& MSA \cite{wu2025medical}
& \ding{51} & \ding{51} & \ding{51}
& 93.76 & 7.01 & 7.01 & 1842 & 16.70 & 2.77 & 1123
& 74.69 & 72.46 & 66.05 & 7.47 & 85.82 \\

& MediCLIP \cite{zhang2024mediclip}
& \ding{51} & \ding{51} & \ding{51}
& 87.80 & 1.05 & 1.05 & 1746 & 16.85 & 2.77 & 1115
& 69.08 & 66.90 & 58.70 & 8.86 & 85.18 \\

& MadCLIP \cite{shiri2025madclip}
& \ding{51} & \ding{51} & \ding{51}
& 89.90 & 3.15 & 3.15 & 1769 & 16.85 & 2.77 & 1123
& 77.54 & 72.13 & 69.69 & 8.75 & 85.05 \\

& \textbf{POU-PEFT (Ours)}
& \ding{51} & \ding{51} & \ding{51}
& 90.32 & 3.57 & 3.57 & 2111 & 17.33 & 3.25 & 1233
& \textbf{80.45} & \textbf{76.30} & \textbf{73.66}
& \textbf{6.14} & \textbf{87.12} \\
\hline

% ==================== CC ====================
\multirow{10}{*}{\textbf{CC}}
& Full
& \ding{51} & \ding{51} & \ding{51}
& 86.75 & 86.75 & -- & 2362 & 15.47 & 2.31 & 1095
& 81.76 & 77.02 & 70.33 & 7.57 & 86.39 \\

& Head \cite{kornblith2019better}
& & & \ding{51}
& 86.75 & $<$0.01 & -- & 1095 & 15.47 & 2.32 & 1095
& 43.14 & 41.00 & 15.21 & 34.28 & 54.23 \\

& Adapter \cite{houlsby2019parameter}
& & \ding{51} & \ding{51}
& 88.50 & 1.76 & 1.76 & 1708 & 15.78 & 2.47 & 1102
& 64.21 & 55.59 & 42.86 & 3.41 & 81.48 \\

& Bias \cite{ravfogel2021bitfit}
& & \ding{51} & \ding{51}
& 86.75 & 0.20 & -- & 1691 & 15.47 & 2.33 & 1095
& 71.49 & 66.05 & 54.06 &  7.43 & 71.46 \\

& LoRA \cite{hu2022lora}
& & \ding{51} & \ding{51}
& 86.75 & -- & -- & 1703 & 15.47 & 2.33 & 1096
& 44.21 & 39.51 & 16.24 & 4.99 & 64.89 \\

& Prompt \cite{jia2022visual}
& \ding{51} & & \ding{51}
& 87.05 & 0.31 & 0.31 & 4677 & 34.40 & 6.37 & 2798
& 75.71 & 67.67 & 58.50 & 12.66 & 71.19 \\

& MSA \cite{wu2025medical}
& \ding{51} & \ding{51} & \ding{51}
& 93.76 & 7.01 & 7.01 & 1842 & 16.70 & 2.77 & 1123
& 78.08 & 73.90 & 64.48 & 6.58 & 86.10 \\

& MediCLIP \cite{zhang2024mediclip}
& \ding{51} & \ding{51} & \ding{51}
& 87.80 & 1.05 & 1.05 & 1746 & 16.85 & 2.77 & 1115
& 79.23 & 72.59 & 64.02 & 7.57 & 85.09 \\

& MadCLIP \cite{shiri2025madclip}
& \ding{51} & \ding{51} & \ding{51}
& 89.90 & 3.15 & 3.15 & 1769 & 16.85 & 2.77 & 1123
& 80.84 & 75.65 & 67.55 & 2.35 & 85.12 \\

& \textbf{POU-PEFT (Ours)}
& \ding{51} & \ding{51} & \ding{51}
& 90.32 & 3.57 & 3.57 & 2111 & 17.33 & 3.25 & 1233
& \textbf{85.06} & \textbf{81.08} & \textbf{74.34}
& \textbf{1.64} & \textbf{87.12} \\
\hline

% ==================== PSC ====================
\multirow{10}{*}{\textbf{PSC}}
& Full
& \ding{51} & \ding{51} & \ding{51}
& 86.75 & 86.75 & -- & 2362 & 15.47 & 2.31 & 1095
& 73.60 & 67.77 & 57.35 & 10.40 & 84.19 \\

& Head \cite{kornblith2019better}
& & & \ding{51}
& 86.75 & $<$0.01 & -- & 1095 & 15.47 & 2.32 & 1095
& 46.92 & 26.87 & 0.44 & 11.94 & 49.76 \\

& Adapter \cite{houlsby2019parameter}
& & \ding{51} & \ding{51}
& 88.50 & 1.76 & 1.76 & 1708 & 15.78 & 2.47 & 1102
& 66.59 & 57.01 & 43.58 & 6.39 & 76.01 \\

& Bias \cite{ravfogel2021bitfit}
& & \ding{51} & \ding{51}
& 86.75 & 0.20 & -- & 1691 & 15.47 & 2.33 & 1095
& 66.87 & 59.82 & 45.20 & 10.30 & 78.58 \\

& LoRA \cite{hu2022lora}
& & \ding{51} & \ding{51}
& 86.75 & -- & -- & 1703 & 15.47 & 2.33 & 1096
& 48.78 & 25.12 & 1.51 & 16.30 & 49.88 \\

& Prompt \cite{jia2022visual}
& \ding{51} & & \ding{51}
& 87.05 & 0.31 & 0.31 & 4677 & 34.40 & 6.37 & 2798
& 68.26 & 58.76 & 47.74 & 13.15 & 66.26 \\

& MSA \cite{wu2025medical}
& \ding{51} & \ding{51} & \ding{51}
& 93.76 & 7.01 & 7.01 & 1842 & 16.70 & 2.77 & 1123
& 72.12 & 64.26 & 53.26 & 12.00 & 82.66 \\

& MediCLIP \cite{zhang2024mediclip}
& \ding{51} & \ding{51} & \ding{51}
& 87.80 & 1.05 & 1.05 & 1746 & 16.85 & 2.77 & 1115
& 72.41 & 63.71 & 54.61 & 12.06 & 84.10 \\

& MadCLIP \cite{shiri2025madclip}
& \ding{51} & \ding{51} & \ding{51}
& 89.90 & 3.15 & 3.15 & 1769 & 16.85 & 2.77 & 1123
& 70.55 & 64.19 & 52.53 & 8.47 & 83.86 \\

& \textbf{POU-PEFT (Ours)}
& \ding{51} & \ding{51} & \ding{51}
& 90.32 & 3.57 & 3.57 & 2111 & 17.33 & 3.25 & 1233
& \textbf{74.46} & \textbf{67.98} & \textbf{58.49}
& \textbf{6.36} & \textbf{85.62} \\
\hline
\end{tabular}%
}

\vspace{2pt}
\begin{minipage}{\textwidth}
\footnotesize
\textit{Note:} Train Mem. and Infer. Mem. denote peak memory usage. All efficiency measurements are conducted in FP32 with a batch size of 32 on an NVIDIA RTX A6000. Training uses activation checkpointing and five runs, while inference uses 20 warm-up and 100 measured iterations. Inference latency is reported per image. The efficiency results are shared across the three datasets.
\end{minipage}
\end{table*}

\subsubsection{Cataract Classification Performance under the Ophthalmic Foundation Model}

We also evaluate the applicability of POU-PEFT to domain-specific VFMs using RETFound as the backbone. As shown in Table~\ref{tab:retfound}, POU-PEFT achieves the best overall performance on NC. Although it performs worse than full fine-tuning on CC and PSC, it outperforms the other PEFT methods on most metrics across the three tasks. This difference may be attributed to the smaller sample sizes of CC and PSC and the domain-specific pre-trained of RETFound, which may limit its transferability to anterior-segment AS-OCT cataract tasks. Overall, POU-PEFT remains competitive when RETFound is adopted as the pre-trained backbone.

\begin{table}[!t]
\caption{Comparison of fine-tuning methods on the CASIA2-NC, CASIA2-CC, and CASIA2-PSC datasets using RETFound. All methods are evaluated in terms of cataract classification performance and reliability.}

\label{tab:retfound}
\centering
\resizebox{\columnwidth}{!}{
\begin{tabular}{c|c|ccc|cc}
\hline
\multirow{2}{*}{\textbf{Task}}
& \multirow{2}{*}{\textbf{Method}}
& \multicolumn{3}{c|}{\textbf{Cataract Classification}}
& \multicolumn{2}{c}{\textbf{Reliability}} \\
\cline{3-7}
& & \textbf{ACC}$\uparrow$
& \textbf{F1}$\uparrow$
& \textbf{Kappa}$\uparrow$
& \textbf{ECE}$\downarrow$
& \textbf{AUC}$\uparrow$ \\
\hline

% ==================== NC ====================
\multirow{10}{*}{\textbf{NC}}
& Full
& 69.29 & 65.81 & 58.72 & 5.35 & 80.94 \\
& Head \cite{kornblith2019better}
& 63.50 & 57.65 & 50.88 & 9.03 & 80.97\\
& Adapter \cite{houlsby2019parameter}
& 61.04 & 55.46 & 47.69 & 10.05 & 80.60\\
& Bias \cite{ravfogel2021bitfit}
& 68.01& 61.84& 56.76& 7.92& 82.77
\\
& LoRA \cite{hu2022lora}
& 63.42& 52.34 & 50.39 & 11.52 & 83.43 \\
& Prompt \cite{jia2022visual}
& 68.22 & 61.79 & 57.06 & 5.40 & 80.39\\
& MSA
& 66.38& 61.35& 54.63& 8.24& 81.73\\
& MediCLIP
& 68.78 & 65.82 & 58.02 & 11.33 & 82.81 \\
& MadCLIP
& 65.21 & 60.66 & 53.22 & 11.19 & 80.51\\
& \textbf{POU-PEFT (Ours)}
& \textbf{74.74} & \textbf{68.05} & \textbf{65.82}
& \textbf{5.09} & \textbf{86.82}\\
\hline

% ==================== CC ====================
\multirow{10}{*}{\textbf{CC}}
& Full
& \textbf{82.99} & \textbf{78.28} & \textbf{72.24}
& \textbf{5.39} & \textbf{93.13} \\
& Head \cite{kornblith2019better}
& 75.86 & 72.60 & 61.02 & 21.81 & 88.02 \\
& Adapter \cite{houlsby2019parameter}
& 71.49 & 66.78 & 53.50 & 19.52 & 85.21 \\
& Bias \cite{ravfogel2021bitfit}
& 74.79 & 70.77 & 59.20 & 18.48 & 87.73 \\
& LoRA \cite{hu2022lora}
& 67.82 & 66.16 & 50.83 & 15.18 & 87.41 \\
& Prompt \cite{jia2022visual}
& 70.42 & 67.40 & 54.36 & 10.43 & 89.73 \\
& MSA
& 71.42 & 69.24 & 55.97 & 14.25 & 77.59\\
& MediCLIP
& 70.04& 63.58& 48.15& 14.03& 90.41 \\
& MadCLIP
& 75.02 & 70.24 & 58.44 & 18.99 & 85.07 \\
& \textbf{POU-PEFT (Ours)}
& 78.85& 73.53& 65.20& 7.09 & 91.18 \\
\hline

% ==================== PSC ====================
\multirow{10}{*}{\textbf{PSC}}
& Full
& \textbf{73.75} & \textbf{65.45} & \textbf{57.05}
& \textbf{5.55} & \textbf{86.34} \\
& Head \cite{kornblith2019better}
& 62.48 & 45.00 & 33.43 & 14.08 & 80.70 \\
& Adapter \cite{houlsby2019parameter}
& 60.67 & 42.37 & 32.91 & 8.75 & 80.49 \\
& Bias \cite{ravfogel2021bitfit}
& 64.44 & 46.96 & 37.82 & 16.52 & 82.54 \\
& LoRA \cite{hu2022lora}
& 60.86& 43.74& 29.92& 16.29& 80.71
\\
& Prompt \cite{jia2022visual}
& 61.58& 47.61& 34.02& 11.51& 79.74
\\
& MSA
& 61.48& 43.85 & 31.25 & 15.45 & 80.12 \\
& MediCLIP
& 60.57& 45.84& 30.33& 17.16& 79.86
\\
& MadCLIP
& 60.62& 45.75 & 30.37 & 14.98 & 80.53 \\
& \textbf{POU-PEFT (Ours)}
& 64.63 & 53.79 & 38.83 & 8.76 & 83.27\\
\hline
\end{tabular}
}
\end{table}

\subsubsection{Comparison with Recent PEFT and Cataract Classification Methods}

Table~\ref{tab:recent_peft_cataract} compares POU-PEFT with recent PEFT methods and representative cataract classification methods on the three datasets.
Compared with recent PEFT methods, POU-PEFT achieves better classification performance across NC, CC, and PSC. Specifically, it improves ACC over the PEFT methods by 11.88\%, 2.53\%, and 2.53\%, respectively, while also achieving superior F1-score and Kappa across the three tasks.
Compared with task-specific cataract classification methods, POU-PEFT improves ACC by 4.16\%, 1.23\%, and 2.15\% on NC, CC, and PSC, respectively, while maintaining calibration and discrimination performance. Overall, these results validate the effectiveness of POU-PEFT across different cataract subtypes.

\begin{table*}[t]
\centering
\caption{Comparison with recent PEFT methods and cataract classification methods.}
\label{tab:recent_peft_cataract}
\renewcommand{\arraystretch}{1.1}
\scriptsize
\begin{tabular}{c|c|c|ccccc}
\hline
\textbf{Task}
& \textbf{Method}
& \textbf{Type}
& \textbf{ACC}$\uparrow$
& \textbf{F1}$\uparrow$
& \textbf{Kappa}$\uparrow$
& \textbf{ECE}$\downarrow$
& \textbf{AUC}$\uparrow$ \\
\hline

% ==================== NC ====================
\multirow{7}{*}{\textbf{NC}}
& EMRR (VCIBA 2025)~\cite{wu2025explainable}
& Cataract Method
& 73.64 & 72.67 & 64.86 & 35.52 & 85.51 \\

& MMNet-Cls (JCM 2026)~\cite{hu2026mmnet}
& Cataract Method
& 76.29 & 75.09 & 68.25 & 8.02 & 83.89 \\

& FreqFiT (MICCAI 2025)~\cite{ly2025freqfit}
& PEFT Method
& 66.14 & 64.96 & 54.95 & 8.92 & 82.52 \\

& DA-VPT (CVPR 2025)~\cite{ren2025davpt}
& PEFT Method
& 68.57 & 66.33 & 57.74 & 7.20 & 81.09 \\

& AOFT (ICCV 2025)~\cite{yang2025aoft}
& PEFT Method
& 65.42 & 64.28 & 54.19 & 10.68 & 87.06 \\

& EPT (MedIA 2024)~\cite{zu2024embedded}
& PEFT Method
& 41.44 & 33.96 & 23.24 & 25.18 & 81.15 \\

& \textbf{POU-PEFT (Ours)}
& Proposed Method
& \textbf{80.45} & \textbf{76.30} & \textbf{73.66}
& \textbf{6.14} & \textbf{87.12} \\
\hline

% ==================== CC ====================
\multirow{7}{*}{\textbf{CC}}
& EMRR (VCIBA 2025)~\cite{wu2025explainable}
& Cataract Method
& 63.83 & 50.40 & 33.17 & 20.08 & 78.39 \\

& MMNet-Cls (JCM 2026)~\cite{hu2026mmnet}
& Cataract Method
& 83.83 & 78.48 & 73.27 & 3.78 & 85.18 \\

& FreqFiT (MICCAI 2025)~\cite{ly2025freqfit}
& PEFT Method
& 64.98 & 61.57 & 47.09 & 12.72 & 81.72 \\

& DA-VPT (CVPR 2025)~\cite{ren2025davpt}
& PEFT Method
& 82.53 & 78.25 & 71.26 & 8.31 & 86.79 \\

& AOFT (ICCV 2025)~\cite{yang2025aoft}
& PEFT Method
& 81.99 & 78.00 & 71.02 & 3.93 & 86.38 \\

& EPT (MedIA 2024)~\cite{zu2024embedded}
& PEFT Method
& 79.00 & 73.56 & 64.93 & 10.39 & 77.09 \\

& \textbf{POU-PEFT (Ours)}
& Proposed Method
& \textbf{85.06} & \textbf{81.08} & \textbf{74.34}
& \textbf{1.64} & \textbf{87.12} \\
\hline

% ==================== PSC ====================
\multirow{7}{*}{\textbf{PSC}}
& EMRR (VCIBA 2025)~\cite{wu2025explainable}
& Cataract Method
& 56.85 & 48.33 & 26.29 & 17.02 & 68.61 \\

& MMNet-Cls (JCM 2026)~\cite{hu2026mmnet}
& Cataract Method
& 72.31 & 65.24 & 54.87 & 9.62 & 86.38 \\

& FreqFiT (MICCAI 2025)~\cite{ly2025freqfit}
& PEFT Method
& 71.41 & 64.19 & 53.65 & 7.52 & 80.33 \\

& DA-VPT (CVPR 2025)~\cite{ren2025davpt}
& PEFT Method
& 71.93 & 63.73 & 53.69 & 8.32 & \textbf{86.46} \\

& AOFT (ICCV 2025)~\cite{yang2025aoft}
& PEFT Method
& 71.07 & 65.02 & 53.42 & 10.35 & 83.49 \\

& EPT (MedIA 2024)~\cite{zu2024embedded}
& PEFT Method
& 62.39 & 50.46 & 34.54 & 6.95 & 75.55 \\

& \textbf{POU-PEFT (Ours)}
& Proposed Method
& \textbf{74.46} & \textbf{67.98} & \textbf{58.49}
& \textbf{6.36} & 85.62 \\
\hline
\end{tabular}
\end{table*}

\subsection{Efficiency and Demographic Fairness Analysis}
In this section, we analyze the efficiency and fairness of POU-PEFT, focusing on its scalability with respect to training data size, computational cost, and robustness across demographic subgroups.

\subsubsection{Impact of Training Data Scale}
\label{subsec:data_efficiency}

We evaluate POU-PEFT using different proportions of available training data. As shown in Table~\ref{tab:data_efficiency}, POU-PEFT outperforms full fine-tuning in low-data settings. With only 10\% of the training data, it achieves ACC of 68.79\%, 60.60\%, and 52.17\% on NC, CC, and PSC, respectively. The advantage is particularly evident at the 10\% and 20\% scales, where POU-PEFT yields clear gains over full fine-tuning across all three datasets. Overall, these results indicate that POU-PEFT is a data-efficient alternative to full fine-tuning, especially when annotations are limited.

\begin{table}[h]
\centering
\caption{Impact of training data scale on POU-PEFT performance on CASIA2-NC, CASIA2-CC, and CASIA2-PSC datasets.}
\label{tab:data_efficiency}
\begin{tabular}{c|c|ccc}
\hline
\multirow{2}{*}{\makecell{\textbf{Training Data}\\\textbf{Proportion}}} 
& \multirow{2}{*}{\textbf{Method}}
& \multicolumn{3}{c}{\textbf{ACC (\%) $\uparrow$}} \\
\cline{3-5}
& & \textbf{NC} & \textbf{CC} & \textbf{PSC} \\
\hline
\multirow{2}{*}{10\%}  
& Full     & 62.67 & 54.56 & 48.83 \\
& POU-PEFT & \textbf{68.79} & \textbf{60.60} & \textbf{52.17} \\
\hline
\multirow{2}{*}{20\%}  
& Full     & 67.48 & 64.14 & 59.05 \\
& POU-PEFT & \textbf{70.73} & \textbf{77.55} & \textbf{71.27} \\
\hline
\multirow{2}{*}{50\%}  
& Full     & 71.62 & 78.31 & \textbf{70.55} \\
& POU-PEFT & \textbf{72.39} & \textbf{83.22} & 70.26 \\
\hline
\multirow{2}{*}{100\%} 
& Full     & 68.68 & 81.76 & 73.60 \\
& POU-PEFT & \textbf{80.45} & \textbf{85.06} & \textbf{74.46} \\
\hline
\end{tabular}
\end{table}

\subsubsection{Computational Efficiency Analysis}
Table~\ref{tab:prompt_performance} compares the classification performance and computational cost of POU-PEFT and traditional prompt learning under different prompt numbers. As the number of prompts increases, the computational cost of traditional prompt learning rises rapidly, whereas POU-PEFT shows only a marginal increase, demonstrating the clear efficiency advantage of the proposed external prompt interaction scheme. Meanwhile, POU-PEFT achieves better classification performance on all three datasets across all prompt settings. These results indicate that POU-PEFT effectively alleviates the computational burden introduced by increasing prompt numbers while maintaining superior classification performance.

\begin{table}[htbp]
\centering
\caption{Performance and computational cost comparison between POU-PEFT and Traditional Prompt with varying numbers of prompts.}
\label{tab:prompt_performance}
\begin{tabular}{c|c|ccc|c}
\hline
\multirow{2}{*}{\textbf{Prompts}} 
& \multirow{2}{*}{\textbf{Method}} 
& \multicolumn{3}{c|}{\textbf{ACC (\%) $\uparrow$}} 
& \multirow{2}{*}{\textbf{GFLOPs$\downarrow$}} \\
\cline{3-5}
& & \textbf{NC} & \textbf{CC} & \textbf{PSC} & \\
\hline
\multirow{2}{*}{25} 
& Traditional & 70.20 & 65.13 & 52.84 & 20.19 \\
& POU-PEFT    & \textbf{78.83} & \textbf{86.13} & \textbf{73.60} & \textbf{16.41} \\
\hline
\multirow{2}{*}{50} 
& Traditional & 73.97 & 75.56 & 55.61 & 24.77 \\
& POU-PEFT    & \textbf{79.65}& \textbf{85.82} & \textbf{72.65} & \textbf{16.72} \\
\hline
\multirow{2}{*}{100} 
& Traditional & 66.46 & 75.71& 68.26& 34.40 \\
& POU-PEFT    & \textbf{80.45} & \textbf{85.06} & \textbf{74.46} & \textbf{17.33} \\
\hline
\multirow{2}{*}{200} 
& Traditional & 67.88 & 58.39 & 59.81 & 55.57 \\
& POU-PEFT    & \textbf{79.01} & \textbf{85.52} & \textbf{73.94} & \textbf{18.57} \\
\hline
\end{tabular}

\vspace{0.5em}
% \footnotesize{
% \textbf{Note:} NC, CC, and PSC denote different cataract categories. ACC represents classification accuracy (\%).
% }
\end{table}

\subsubsection{Demographic Fairness Evaluation}
\label{subsec:demographic_fairness}
We evaluate the demographic fairness of POU-PEFT across age- and sex-based subgroups, excluding samples with missing demographic information. As shown in Table~\ref{tab:demographic_fairness_all}, POU-PEFT achieves strong overall subgroup performance with relatively balanced results across most demographic settings. It is competitive in both age- and sex-based evaluations, and is particularly effective on NC and CC, where it achieves the best performance in most subgroups. Moreover, POU-PEFT generally maintains low ECE values while improving subgroup accuracy, indicating an advantage in both predictive performance and calibration. 

Table~\ref{tab:fairness_equity_scaled} evaluates demographic fairness using subgroup disparities and equity-scaled metrics. POU-PEFT achieves favorable ES-ACC and ES-F1 results across most settings, again especially for NC and CC, indicating a good balance between overall predictive performance and subgroup equity. Taken together, these findings demonstrate that POU-PEFT offers improved demographic robustness and fairness for AS-OCT-based cataract classification.

\begin{table*}[!ht]
\caption{Comparison of different fine-tuning methods across \textbf{Age} and \textbf{Sex} subgroups using the Swin-T backbone for NC, CC, and PSC datasets.
We report accuracy (ACC), F1 score, Cohen’s Kappa, and Expected Calibration Error (ECE).
Bold numbers indicate the best performance within each subgroup.}
\label{tab:demographic_fairness_all}
\centering
\renewcommand{\arraystretch}{1.1}
\scriptsize
\begin{tabular}{c|c|cccc|cccc|cccc}
\hline
\multirow{2}{*}{Subgroup} & \multirow{2}{*}{Method}
& \multicolumn{4}{c|}{\textbf{NC}}
& \multicolumn{4}{c|}{\textbf{CC}}
& \multicolumn{4}{c}{\textbf{PSC}} \\
\cline{3-14}
& & ACC$\uparrow$ & F1$\uparrow$ & Kappa$\uparrow$ & ECE$\downarrow$
& ACC$\uparrow$ & F1$\uparrow$ & Kappa$\uparrow$ & ECE$\downarrow$
& ACC$\uparrow$ & F1$\uparrow$ & Kappa$\uparrow$ & ECE$\downarrow$ \\
\hline

% ==================== Age < 60 ====================
\multicolumn{14}{c}{Age} \\
\hline
\multirow{10}{*}{\textbf{Age $<$ 60}}
& Full
& 78.77 & 55.47 & 54.35 & 10.10
& 84.35 & 66.78 & 49.61 & 8.31
& 87.34 & 51.45 & 49.02 & 20.10 \\

& Head
& 76.27 & 53.32 & 55.02 & 15.47
& 43.66 & 52.70 & 11.78 & 34.61
& 79.62 & 31.57 & -1.02 & 25.32 \\

& Adapter
& 80.98 & 64.79 & 60.19 & 9.32
& 71.21 & \textbf{69.77} & 31.42 & 9.59
& 85.30 & 48.50 & 37.05 & 9.53 \\

& Bias
& 80.31 & 54.67 & 58.99 & 14.27
& 78.97 & 44.81 & 40.87 & 10.61
& 88.65 & 53.40 & 48.93 & 12.76 \\

& LoRA
& 77.43 & 52.28 & 55.75 & 15.05
& 45.23 & 58.34 & 10.91 & 49.95
& 84.43 & 35.46 & 2.85 & 21.32 \\

& Prompt
& 78.29 & 51.56 & 50.61 & 10.88
& 84.82 & 58.48 & 40.90 & 7.39
& 85.15 & 50.60 & 42.03 & 7.52 \\

& MSA
& 85.12 & 57.34 & 70.08 & 9.27
& 85.55 & 52.41 & 56.78 & 3.65
& \textbf{90.54} & 56.42 & 53.75 & 11.99 \\

& MediCLIP
& 90.52 & 65.22 & 81.02 & 11.19
& 88.76 & 50.01 & 54.33 & \textbf{2.55}
& 90.10 & \textbf{57.87} & \textbf{57.54} & 11.08 \\

& MadCLIP
& 89.67 & 61.46 & 79.41 & 10.48
& 88.60 & 51.99 & 57.69 & 4.01
& 83.41 & 50.70 & 41.16 & 7.90 \\

& \textbf{POU-PEFT (Ours)}
& \textbf{95.55} & \textbf{67.25} & \textbf{91.32} & \textbf{8.00}
& \textbf{90.21} & 54.45 & \textbf{65.15} & 3.06
& 88.79 & 55.53 & 54.06 & \textbf{4.07} \\
\hline

% ==================== Age >= 60 ====================
\multirow{10}{*}{\textbf{Age $\ge$ 60}}
& Full
& 62.86 & 59.57 & 46.51 & 9.26
& 74.52 & 50.80 & 51.00 & 10.80
& \textbf{59.28} & \textbf{67.00} & \textbf{32.96} & 15.48 \\

& Head
& 63.14 & 56.74 & 45.55 & 19.51
& 40.61 & 42.29 & 3.65 & 34.18
& 12.21 & 33.65 & 0.76 & 45.81 \\

& Adapter
& 63.22 & 60.59 & 47.23 & 8.92
& 50.77 & 62.32 & 16.84 & 9.75
& 53.52 & 64.17 & 26.87 & \textbf{6.64} \\

& Bias
& 67.45 & 68.34 & 53.15 & 14.84
& 58.74 & 53.70 & 27.12 & 25.92
& 48.24 & 62.15 & 23.27 & 13.91 \\

& LoRA
& 63.75 & 60.83 & 46.44 & 18.55
& 40.80 & 47.37 & 5.59 & 53.02
& 10.25 & 34.74 & 1.00 & 54.53 \\

& Prompt
& 58.01 & 64.30 & 41.76 & 18.06
& 59.39 & 43.38 & 31.03 & 23.53
& 49.80 & 64.66 & 23.32 & 30.91 \\

& MSA
& 68.13 & 65.47 & 54.41 & 8.08
& 67.47 & 57.28 & 42.12 & 14.01
& 51.23 & 48.59 & 27.63 & 27.39 \\

& MediCLIP
& 57.40 & 61.71 & 39.63 & 11.48
& 62.64 & 54.40 & 39.57 & 17.00
& 52.56 & 49.56 & 27.54 & 24.15 \\

& MadCLIP
& 70.47 & 67.72 & 56.91 & 9.98
& 67.47 & 58.68 & 45.21 & 9.65
& 54.45 & 53.12 & 26.75 & 9.23 \\

& \textbf{POU-PEFT (Ours)}
& \textbf{72.37} & \textbf{71.51} & \textbf{59.55} & \textbf{7.32}
& \textbf{76.21} & \textbf{70.95} & \textbf{57.34} & \textbf{2.92}
& 57.20 & 56.11 & 29.60 & 15.81 \\
\hline

% ==================== Male ====================
\multicolumn{14}{c}{Sex} \\
\hline
\multirow{10}{*}{\textbf{Male}}
& Full
& 62.49 & 62.60 & 48.46 & 9.30
& 75.93 & \textbf{74.23} & 61.04 & 13.36
& \textbf{65.62} & \textbf{66.53} & \textbf{48.45} & 8.38 \\

& Head
& 62.81 & 58.92 & 47.39 & 17.47
& 38.89 & 38.51 & 6.74 & 37.96
& 29.30 & 34.23 & 1.04 & 29.03 \\

& Adapter
& 65.03 & 63.98 & 51.67 & 8.79
& 58.15 & 47.41 & 30.58 & 7.77
& 59.96 & 60.73 & 40.12 & \textbf{7.81} \\

& Bias
& 69.55 & 69.96 & 58.02 & 14.97
& 69.23 & 64.59 & 49.22 &  6.55
& 55.27 & 56.17 & 33.11 & 8.42 \\

& LoRA
& 62.73 & 60.91 & 47.94 & 16.05
& 41.11 & 36.76 & 6.07 & 54.23
& 30.27 & 35.38 & 2.58 & 36.46 \\

& Prompt
& 55.04 & 58.75 & 40.23 & 22.12
& 65.93 & 63.36 & 42.22 & 20.87
& 57.03 & 57.01 & 34.94 & 23.50 \\

& MSA
& 66.14 & 65.38 & 53.68 & 10.33
& 73.08 & 66.05 & 54.72 & 11.50
& 56.45 & 51.25 & 34.66 & 27.97 \\

& MediCLIP
& 63.92 & 63.73 & 50.14 & 11.01
& 70.63 & 63.20 & 44.18 & 15.93
& 58.01 & 52.13 & 36.33 & 20.19 \\

& MadCLIP
& 69.23 & 63.50 & 57.00 & 10.56
& 73.43 & 66.59 & 51.62 & 10.38
& 58.59 & 57.33 & 38.19 & 8.76 \\

& \textbf{POU-PEFT (Ours)}
& \textbf{74.62} & \textbf{72.80} & \textbf{64.71} & \textbf{7.71}
& \textbf{79.02} & 71.51 & \textbf{62.66} & \textbf{6.14}
& 60.35 & 59.92 & 41.40 & 8.72 \\
\hline

% ==================== Female ====================
\multirow{10}{*}{\textbf{Female}}
& Full
& 70.46 & 66.61 & 59.90 & 8.78
& 81.14 & 78.81 & 70.74 & 8.12
& 72.64 & 68.93 & 57.45 & 12.96 \\

& Head
& 69.44 & 65.43 & 58.46 & 18.93
& 43.32 & 44.12 & 16.27 & 33.22
& 43.54 & 34.18 & 1.50 & 15.31 \\

& Adapter
& 70.46 & 66.60 & 59.94 & 8.24
& 63.19 & 61.17 & 44.11 & 4.60
& 68.97 & 64.36 & 51.00 & \textbf{3.31} \\

& Bias
& 72.25 & 69.10 & 62.59 & 15.19
& 69.71 & 66.25 & 53.42 &  7.00
& 68.39 & 64.34 & 49.86 & 6.54 \\

& LoRA
& 70.69 & 66.54 & 60.12 & 18.42
& 43.88 & 44.97 & 17.63 & 50.06
& 44.20 & 34.05 & 1.34 & 20.27 \\

& Prompt
& 68.41 & 64.84 & 57.23 & 12.86
& 76.09 & 71.17 & 61.70 & 12.12
& 66.39 & 63.10 & 47.65 & 15.22 \\

& MSA
& 76.76 & 73.95 & 68.78 & 9.41
& 78.51 & 76.08 & 66.83 & 6.28
& 72.81 & 68.16 & 56.80 & 9.59 \\

& MediCLIP
& 68.68 & 66.64 & 58.30 & 9.92
& 78.63 & 74.37 & 66.00 & 7.41
& 73.06 & 67.83 & 57.95 & 10.56 \\

& MadCLIP
& 79.76 & 74.74 & 72.67 & 11.64
& 80.57 & 77.42 & 69.43 & \textbf{2.15}
& 70.48 & 66.82 & 54.28 & 3.76 \\

& \textbf{POU-PEFT (Ours)}
& \textbf{82.17} & \textbf{77.83} & \textbf{75.94} & \textbf{7.62}
& \textbf{85.26} & \textbf{83.13} & \textbf{77.19} & 2.73
& \textbf{74.43} & \textbf{70.60} & \textbf{60.54} & 3.80 \\
\hline

\end{tabular}
\end{table*}

\begin{table*}[t]
\centering
\caption{Demographic fairness comparison of different fine-tuning methods on the NC, CC, and PSC datasets.}
\label{tab:fairness_equity_scaled}

\setlength{\tabcolsep}{2.2pt}
\renewcommand{\arraystretch}{1.15}
\scriptsize
\resizebox{\textwidth}{!}{%
\begin{tabular}{c|c|ccccc|ccccc|ccccc}
\hline
\multirow{2}{*}{\textbf{Factor}}
& \multirow{2}{*}{\textbf{Method}}
& \multicolumn{5}{c|}{\textbf{NC}}
& \multicolumn{5}{c|}{\textbf{CC}}
& \multicolumn{5}{c}{\textbf{PSC}} \\
\cline{3-17}
&
& \textbf{ES-ACC}$\uparrow$
& $\Delta$\textbf{ACC}$\downarrow$
& \textbf{ES-F1}$\uparrow$
& $\Delta$\textbf{F1}$\downarrow$
& \textbf{$p$-value}
& \textbf{ES-ACC}$\uparrow$
& $\Delta$\textbf{ACC}$\downarrow$
& \textbf{ES-F1}$\uparrow$
& $\Delta$\textbf{F1}$\downarrow$
& \textbf{$p$-value}
& \textbf{ES-ACC}$\uparrow$
& $\Delta$\textbf{ACC}$\downarrow$
& \textbf{ES-F1}$\uparrow$
& $\Delta$\textbf{F1}$\downarrow$
& \textbf{$p$-value} \\
\hline

% ==================== Age ====================
\multirow{10}{*}{\textbf{Age}}
& Full
& 61.09 & 15.91 & 55.25 & 4.10 & $<0.05$
& 72.33 & 9.83 & 50.69 & 15.98 & $<0.05$
& \textbf{57.25} & \textbf{28.06} & 51.25 & 15.55 & $<0.05$ \\

& Head
& 61.61 & 13.13 & 53.21 & \textbf{3.42} & $<0.05$
& 40.89 & \textbf{3.05} & 43.02 & 10.41 & $<0.05$
& 27.43 & 67.41 & 31.95 & 2.08 & $<0.05$ \\

& Adapter
& 61.23 & 17.76 & 60.16 & 4.20 & $<0.05$
& 50.64 & 20.44 & \textbf{61.47} & 7.45 & $<0.05$
& 52.67 & 31.78 & 48.70 & 15.67 & $<0.05$ \\

& Bias
& 65.46 & \textbf{12.86} & 54.11 & 13.67 & $<0.05$
& 59.46 & 20.24 & 60.66 & 8.89  & $<0.05$
& 48.75 & 40.41 & 53.13 & 8.75 & $<0.05$ \\

& LoRA
& 62.10 & 13.68 & 52.10 & 8.55 & $<0.05$
& 41.19 & 4.43 & 47.63 & 10.97 & $<0.05$
& 27.18 & 74.18 & 34.85 & 0.72 & $<0.05$ \\

& Prompt
& 56.66 & 20.28 & 51.38 & 12.74 & $<0.05$
& 57.49 & 25.43 & 44.25 & 15.10 & $<0.05$
& 49.85 & 35.35 & 50.53 & 14.06 & $<0.05$ \\

& MSA
& 65.50 & 16.99 & 56.79 & 8.13 & $<0.05$
& 64.80 & 18.08 & 52.30 & 4.87 & $<0.05$
& 50.88 & 39.31 & 48.69 & 7.83 & $<0.05$ \\

& MediCLIP
& 55.56 & 33.12 & 61.31 & 3.51 & $<0.05$
& 60.02 & 26.12 & 50.01 & \textbf{4.39} & $<0.05$
& 51.86 & 37.54 & 49.59 & 8.31 & $<0.05$ \\

& MadCLIP
& 67.17 & 19.20 & 60.78 & 6.26 & $<0.05$
& 64.42 & 21.13 & 51.87 & 6.69 & $<0.05$
& 53.45 & 28.96 & 50.68 & 2.42 & $<0.05$ \\

& \textbf{POU-PEFT (Ours)}
& \textbf{68.16} & 23.18 & \textbf{66.55} & 4.26 & --
& \textbf{72.99} & 14.00 & 53.82 & 16.50 & --
& 55.47 & 31.59 & \textbf{55.50} & \textbf{0.58} & -- \\
\hline

% ==================== Sex ====================
\multirow{10}{*}{\textbf{Sex}}
& Full
& 61.57 & 7.97 & 62.11 & 4.01 & $<0.05$
& 74.65 & 5.21 & \textbf{73.17} & 4.58 & $<0.05$
& \textbf{64.60} & \textbf{7.02} & \textbf{66.14} & 2.40 & $<0.05$ \\

& Head
& 62.01 & 6.63 & 58.37 & 6.51 & $<0.05$
& 39.36 & 4.43 & 39.12 & 5.61 & $<0.05$
& 31.88 & 14.24 & 34.19 & \textbf{0.05} & $<0.05$ \\

& Adapter
& 64.26 & 5.43 & 63.62 & 2.62 & $<0.05$
& 57.76 & 5.04 & 47.72 & 13.76 & $<0.05$
& 59.14 & 9.01 & 60.35 & 3.63 & $<0.05$ \\

& Bias
& 69.04 & \textbf{2.70} & 68.94 & \textbf{0.86} & $<0.05$
& 71.15 & \textbf{0.48} & 64.98 & \textbf{1.65} & $<0.05$
& 54.66 & 13.12 & 55.70 & 8.17 & $<0.05$ \\

& LoRA
& 61.79 & 7.96 & 60.33 & 5.63 & $<0.05$
& 41.35 & 2.77 & 37.76 & 8.21 & $<0.05$
& 32.68 & 13.93 & 34.26 & 1.33 & $<0.05$ \\

& Prompt
& 54.45 & 13.37 & 58.25 & 6.09 & $<0.05$
& 64.46 & 10.16 & 62.39 & 7.81 & $<0.05$
& 56.43 & 9.36 & 56.61 & 6.09 & $<0.05$ \\

& MSA
& 64.59 & 10.62 & 64.17 & 8.57 & $<0.05$
& 71.89 & 5.43 & 64.59 & 10.03 & $<0.05$
& 55.54 & 16.36 & 51.07 & 16.91 & $<0.05$ \\

& MediCLIP
& 63.29 & 4.76 & 63.34 & 2.91 & $<0.05$
& 69.10 & 8.00 & 61.87 & 11.17 & $<0.05$
& 56.96 & 15.05 & 51.84 & 15.70 & $<0.05$ \\

& MadCLIP
& 67.40 & 10.53 & 62.14 & 11.24 & $<0.05$
& 71.87 & 7.14 & 64.97 & 10.83 & $<0.05$
& 57.68 & 11.89 & 56.69 & 9.49 & $<0.05$ \\

& \textbf{POU-PEFT (Ours)}
& \textbf{72.89} & 7.55 & \textbf{71.71} & 5.03 & --
& \textbf{77.32} & 6.24 & 69.27 & 11.62 & --
& 59.07 & 14.08 & 58.96 & 10.68 & -- \\
\hline

\end{tabular}%
}
\end{table*}

\subsection{Generalizability Analysis}
Table~\ref{tab:ood} presents the performance of POU-PEFT and the competing fine-tuning methods on the three independent OOD test sets. All methods show lower performance than on the internal test sets, which may reflect both image-domain differences and the class-distribution shift caused by the absence of normal cases. POU-PEFT achieves competitive results on several metrics, while the overall results indicate that the combined distribution shifts remain challenging. Larger and more representative multicenter cohorts are needed for a more comprehensive assessment of OOD generalizability.

\begin{table}[t]
\caption{Out-of-distribution (OOD) performance comparison of POU-PEFT and other fine-tuning methods.}
\label{tab:ood}
\centering
\renewcommand{\arraystretch}{1.1}
\setlength{\tabcolsep}{5.2pt}
\begin{tabular}{c|cc|cc|cc}
\hline
\multirow{2}{*}{Method} 
& \multicolumn{2}{c|}{NC} 
& \multicolumn{2}{c|}{CC} 
& \multicolumn{2}{c}{PSC} \\
& ACC$\uparrow$ & F1$\uparrow$ 
& ACC$\uparrow$ & F1$\uparrow$ 
& ACC$\uparrow$ & F1$\uparrow$ \\
\hline
Full      
& 22.07 & 20.89 
& 24.45 & 23.39 
& 46.67 & \textbf{52.89} \\

Head      
& 29.62 & 17.50 
& 38.47 & 20.67 
& 7.78 & 13.37 \\

Adapter   
& 11.07 & 12.82 
& 42.54 & 28.09 
& 24.81 & 29.56 \\

Bias      
& 26.38 & 22.69 
& 35.53 & 26.91 
& 30.37 & 36.02 \\

LoRA      
& 35.59 & 26.02 
& \textbf{43.85} & 27.84 
& 9.26 & 15.91 \\

Prompt    
& 30.75 & 20.65 
& 9.70 & 10.63 
& 29.26 & 33.81 \\

MSA
& 32.87 & 21.79
& 38.71 & 29.52
& 37.04 & 37.22 \\

MediCLIP
& 34.33 & 21.06
& 21.68 & 21.71
& 10.37 & 14.37 \\

MadCLIP
& 36.58 & 25.72
& 39.20 & 21.03
& 16.30 & 22.17 \\

Ours      
& \textbf{39.63} & \textbf{26.44}
& 41.65 & \textbf{33.09}
& \textbf{51.11} & 47.99 \\
\hline
\end{tabular}
\end{table}

\subsection{Visualization}

\subsubsection{Grad-CAM Visualization}
\begin{figure*}[t]
	\centering
	\includegraphics[width=0.8\linewidth]{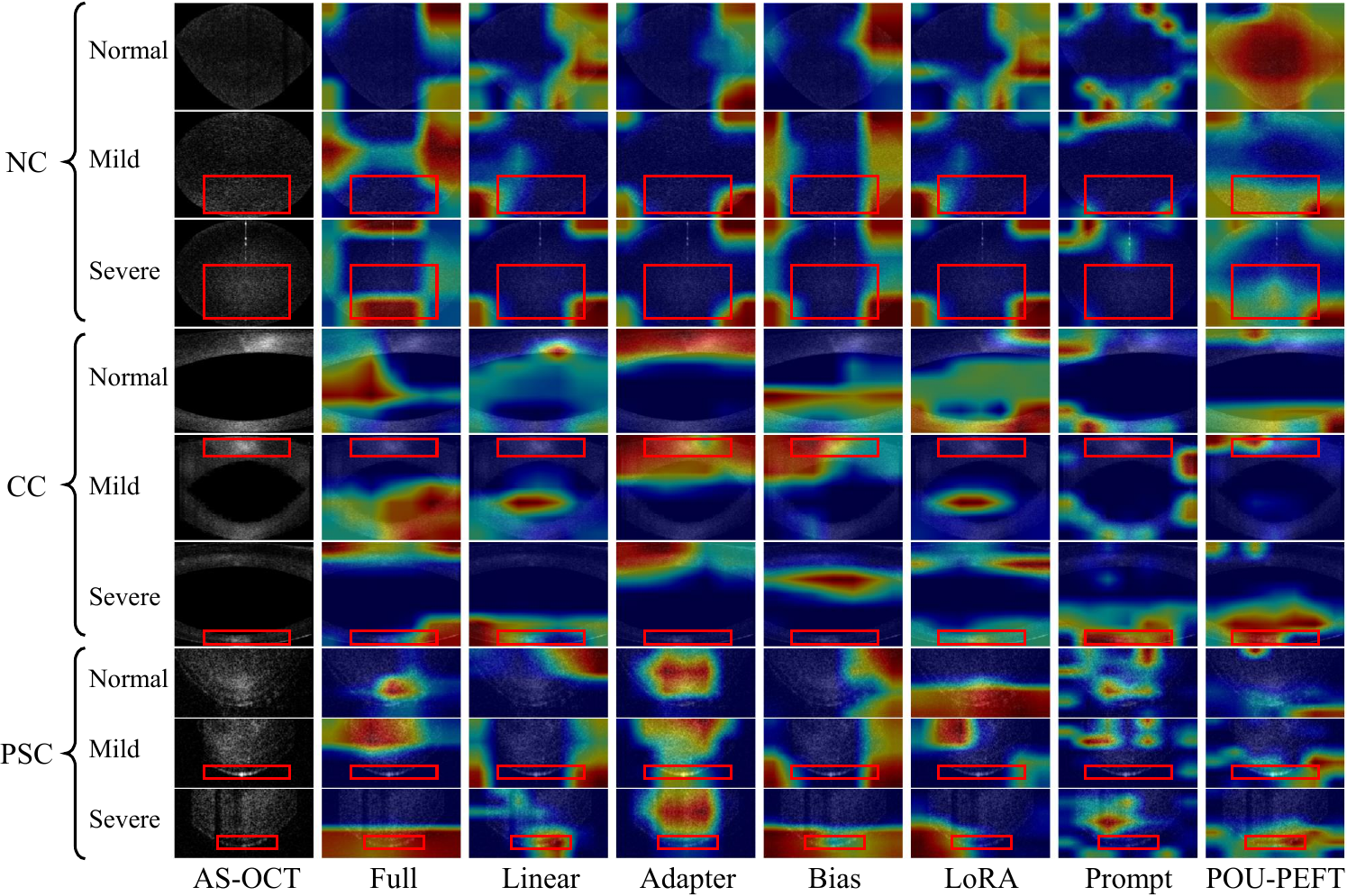}
	\caption{Grad-CAM visualization results of POU-PEFT and other fine-tune methods on the CASIA2-NC, CASIA2-CC and CASIA2-PSC dataset.}
	\label{gradcam}
\end{figure*}

Fig.~\ref{gradcam} shows the Grad-CAM activation maps for interpretability analysis. The red bounding boxes indicate the pathological opacity regions. POU-PEFT generates more accurate and concentrated attention on these clinically relevant areas than the baseline methods. In particular, it captures diagnostically meaningful patterns, including differences in sensitivity across regions\cite{zhang2024regional}. In contrast, the other fine-tuning methods often produce diffuse activations or attend to irrelevant regions outside the annotated boxes.

\subsubsection{Prompt and Adapter Visualization}
\begin{figure*}[!ht]
	\centering
	\includegraphics[width=1.0\linewidth]{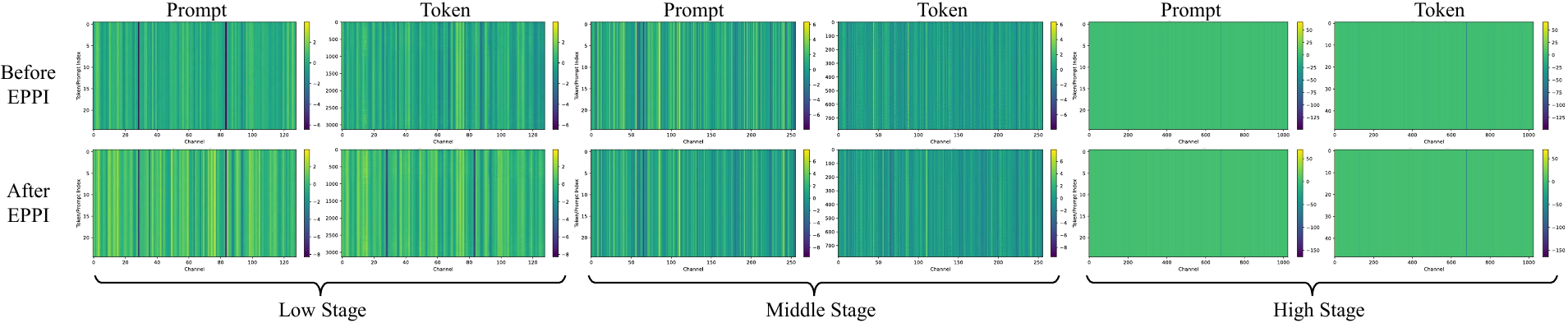}
\caption{Heatmap visualization of pathology-aware prompts and tokens before and after the EPPI operator across three stages of POU-PEFT with Swin-T.}
	\label{prompt}
\end{figure*}

To explore the interpretability of POU-PEFT, we visualize the learned prompt representations and feature statistics across three stages. As shown in Fig.~\ref{prompt}, the visualization before and after the EPPI operator demonstrates that the pathology-aware prompts effectively influence the token representations. 
These changes illustrate how the learned pathology-aware prompts modulate cataract-region token representations to facilitate pathology-relevant feature learning.
% This observable modulation validates the successful injection of effective expert priors.

\begin{figure*}[!ht]
	\centering
	\includegraphics[width=1.0\linewidth]{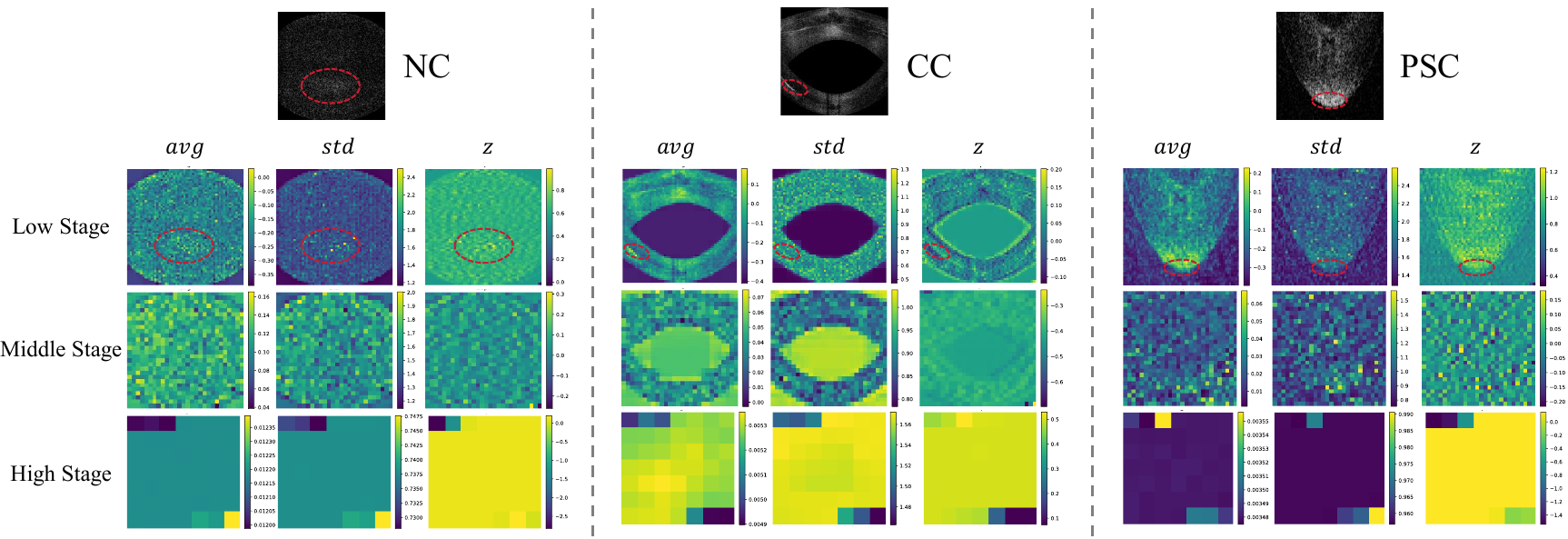}
	\caption{Visualization of token-wise descriptors ($avg$ and $std$) and relative weights $z$ across three stages of POU-PEFT with Swin-T, where red dashed lines mark the pathology-relevant regions.}
	\label{adapt}
\end{figure*}

Furthermore, Fig.~\ref{adapt} illustrates the token-wise descriptors ($\mathrm{avg}$ and $\mathrm{std}$) along with the relative weights $z$.
% Notably, at the low stage, the two descriptors exhibit complementary spatial patterns, and the relative weights derived from them closely align with pathology-relevant regions (highlighted by red dashed lines), confirming that the incorporated expert priors effectively guide the model’s attention.
Notably, at the low stage, the two descriptors exhibit complementary spatial patterns, and the relative weights derived from them closely align with pathology-relevant regions (highlighted by red dashed lines), suggesting that the learned relative weights help emphasize pathology-relevant token representations.
With the progressive aggregation of features at the high stage, the activation regions become increasingly stable, capturing more consistent high-level semantic abstractions.

Together, these results provide qualitative evidence for the improved accuracy and calibration achieved through our pathology-guided prompt learning.

\subsubsection{Prompt Injection Visualization in EPPI}

\begin{figure}[!ht]
\centering
\includegraphics[width=0.45\textwidth]{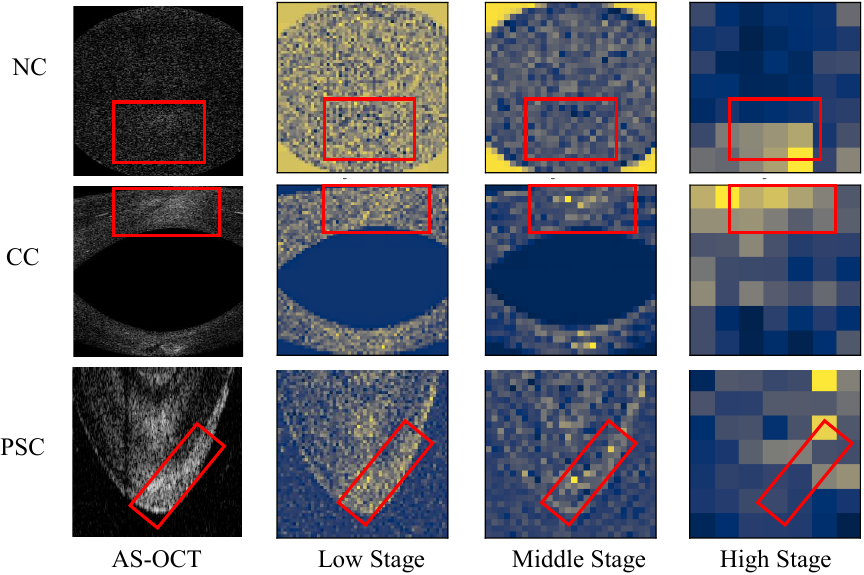}
\caption{Visualization of regional response patterns of pathology-aware prompts 
and image tokens in the EPPI block on representative NC, CC, and PSC AS-OCT images.}
\label{fig:eppi_response}
\end{figure}

We visualize the regional responses of the prompts and image tokens across different stages. As shown in Fig.~\ref{fig:eppi_response}, representative pathological regions of NC, CC, and PSC are highlighted by red bounding boxes based on expert annotations. The learned prompts exhibit evident responses within these pathology-relevant regions, which are particularly pronounced at the high stage. 
These observations indicate that the learned prompt responses are associated with cataract-related regions, while the clinical interpretation of individual prompts requires further investigation.

\subsubsection{Statistical Visualization of Avg and Std Descriptors in PRE}

\begin{figure}[!ht]
\centering
\includegraphics[width=0.98\linewidth]{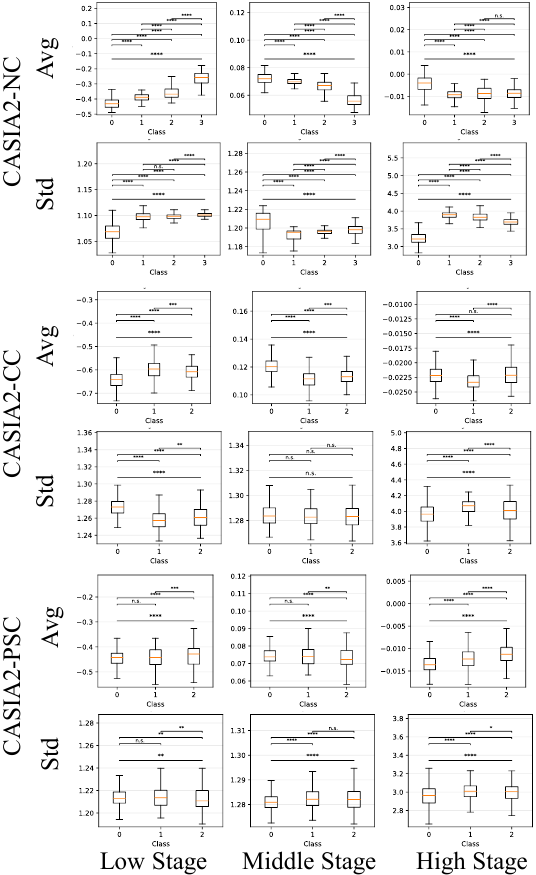}
\caption{Statistical analysis of Avg and Std descriptors in the PRE module across 
different stages and cataract severity levels on CASIA2-NC, CASIA2-CC, and 
CASIA2-PSC. Statistical significance is denoted as n.s. ($p \geq 0.05$), 
* ($p < 0.05$), ** ($p < 0.01$), *** ($p < 0.001$), and **** ($p < 0.0001$).}
\label{fig:pre_statistics}
\end{figure}

To analyze the Avg and Std descriptors used in PRE, we compare their distributions across different stages and cataract severity levels. As shown in Fig.~\ref{fig:pre_statistics}, although the distributions of Avg and Std vary across different stages, most comparisons between different cataract severity levels show statistically significant differences at each stage. Similar patterns can be observed on CASIA2-NC, CASIA2-CC, and CASIA2-PSC. These results indicate that the Avg and Std descriptors derived from cataract-region token representations can capture severity-related variations, supporting their use for pathology relevance calibration in PRE.

\subsection{Ablation Study}
\label{subsec:ablation}
In this section, we perform ablation experiments to evaluate the contribution of each component within the POU-PEFT framework and investigate the effect of lens structure segmentation. All experiments are conducted on three cataract datasets (CASIA2-NC, CASIA2-CC, and CASIA2-PSC) using Swin-T as the backbone.

\subsubsection{Effect of POU-PEFT Components}
\begin{figure}[!ht]
	\centering
	\includegraphics[width=0.9\linewidth]{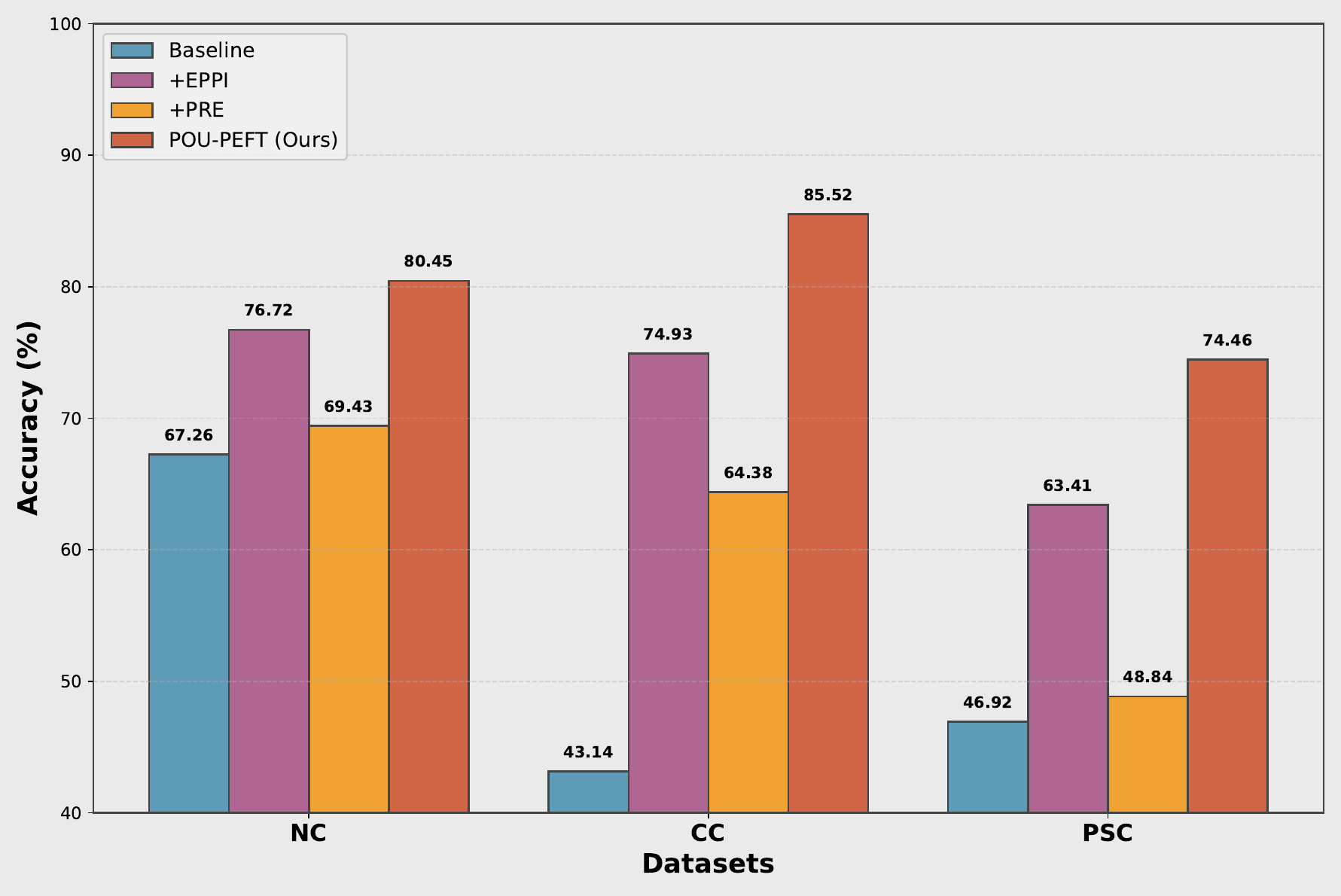}
	\caption{Effectiveness of different components in POU-PEFT.}
	\label{ablation}
\end{figure}

Fig.~\ref{ablation} illustrates the cataract classification performance when integrating the EPPI and PRE modules. The results demonstrate that incorporating EPPI or PRE individually improves metrics over the baseline. Notably, their combination yields further performance gains, achieving an improvement of over 13\% across all three datasets. These findings confirm that POU-PEFT effectively combines the strengths of prompt injection and adapter-based fine-tuning to boost accuracy.

\subsubsection{Effect of the PSAP Operator Settings}
Table~\ref{tab:psap_effect} compares different statistical settings for the PSAP operator within the PRE module. Both average (Avg) and standard deviation (Std) descriptors result in significant performance gains, indicating that these pathology-relevant features enhance the model’s characterization capability. Furthermore, combining both statistics (Avg + Std) provides the best results, suggesting that they capture complementary information beneficial for classification.

\begin{table}
\centering
\caption{Comparison of different PSAP operator settings on three cataract datasets.}
\begin{tabular}{c|c|c|c}
\hline
\textbf{Feature Setting} & \textbf{NC} & \textbf{CC} & \textbf{PSC} \\
\hline
% \rowcolor{red!15}
None        & 68.54 & 68.35 & 64.01 \\
Avg         & 75.70 & 81.30 & 72.45 \\
Std         & 74.91 & 81.53 & 73.84 \\
Avg + Std   & \textbf{80.45}& \textbf{85.06} & \textbf{74.46}\\
\hline
\end{tabular}
\label{tab:psap_effect}
\end{table}

\subsubsection{Effect of Lens Structure Segmentation}

Table~\ref{tab:roi_comparison} compares the classification performance with and without lens structure segmentation. Specifically, MM-UNet~\cite{xiao2024mm} is adopted as a shared preprocessing model to segment the nucleus, cortex, and posterior subcapsule for NC, CC, and PSC classification, respectively, and the same segmentation procedure is applied to all compared methods. Overall, lens structure segmentation generally improves classification performance and leads to more stable results by suppressing irrelevant image content and emphasizing pathology-relevant lens structures. Although the magnitude of improvement varies across methods and tasks, the segmented inputs provide a more focused representation for cataract classification. Notably, POU-PEFT benefits from lens structure segmentation and achieves the best classification performance after segmentation, demonstrating its superior capability in exploiting pathology-relevant structural information.

\begin{table*}[!ht]
\centering
\caption{Effect of lens structure segmentation on cataract classification performance. 
$\Delta$ACC denotes the change in ACC after lens structure segmentation (With $-$ Without).}
\label{tab:roi_comparison}
\renewcommand{\arraystretch}{1.25}
\setlength{\tabcolsep}{3.5pt}

% \resizebox{\textwidth}{!}{
\begin{tabular}{c|c|cccccccccc}
\hline
\textbf{Dataset}
& \textbf{Segmentation}
& \textbf{Full}
& \textbf{Head}
& \textbf{Adapter}
& \textbf{Bias}
& \textbf{LoRA}
& \textbf{Prompt}
& \textbf{MSA}
& \textbf{MediCLIP}
& \textbf{MadCLIP}
& \textbf{POU-PEFT} \\
\hline

% ==================== NC ====================
\multirow{3}{*}{\textbf{NC}}
& Without
& 27.40
& 38.24
& 68.41
& 66.78
& 38.18
& 60.29
& 67.64
& 65.45
& 62.96
& 66.46 \\

& With
& 68.68
& 67.26
& 69.40
& 70.84
& 68.36
& 66.46
& 74.69
& 69.08
& 77.54
& 80.45 \\

& $\Delta$ACC
& +41.28
& +29.02
& +0.99
& +4.06
& +30.18
& +6.17
& +7.05
& +3.63
& +14.58
& +13.99 \\
\hline

% ==================== CC ====================
\multirow{3}{*}{\textbf{CC}}
& Without (entire image)
& 55.66
& 61.28
& 68.80
& 71.42
& 64.53
& 70.23
& 74.41
& 74.26
& 72.36
& 81.87 \\

& With (automatic ROI)
& 81.76
& 43.14
& 64.21
& 71.49
& 44.21
& 75.71
& 78.08
& 79.23
& 80.84
& 85.06 \\

& $\Delta$ACC
& +26.10
& -18.14
& -4.59
& +0.07
& -20.32
& +5.48
& +3.67
& +4.97
& +8.48
& +3.19 \\
\hline

% ==================== PSC ====================
\multirow{3}{*}{\textbf{PSC}}
& Without (entire image)
& 48.83
& 55.85
& 67.40
& 66.78
& 52.84
& 60.19
& 69.27
& 70.03
& 67.35
& 71.37 \\

& With (automatic ROI)
& 73.60
& 46.92
& 66.59
& 66.87
& 48.78
& 68.26
& 72.12
& 72.41
& 70.55
& 74.46 \\

& $\Delta$ACC
& +24.77
& -8.93
& -0.81
& +0.09
& -4.06
& +8.07
& +2.85
& +2.38
& +3.20
& +3.09 \\
\hline

\end{tabular}%
% }
\end{table*}

\section{Conclusion}
In this work, we tackled the challenging task of achieving accurate and reliable cataract classification from AS-OCT images under limited data and computational constraints. 
To this end, we proposed a novel Pathology-Oriented Unified Parameter-Efficient Fine-Tuning (POU-PEFT) framework that integrates pathology-aware prompt learning and adaptive adapter design to enhance both efficiency and pathology-relevant representation learning.
Extensive experiments on three AS-OCT cataract datasets demonstrated that POU-PEFT consistently outperforms existing DNNs and PEFT methods in terms of classification accuracy, fairness, and computational efficiency. 
However, the current framework has not yet been extensively validated on large-scale or multi-center datasets, and the interpretability of pathology-aware prompts requires further investigation.
In the future, we plan to explore large-scale multi-modal ophthalmic datasets and extend the proposed framework to multi-task settings, such as cataract grading and cross-disease analysis for robust and trustworthy ocular disease diagnosis.

\vspace{1cm}

\bibliographystyle{ieeetr}
\bibliography{mybibliography}

\end{document}